\documentclass[letterpaper]{article}
\pdfinfoomitdate=1 \pdftrailerid{} \pdfsuppressptexinfo=-1
\usepackage[preprint]{aaai2027}
\usepackage[hyphens]{url}
\usepackage{graphicx}
\usepackage{natbib}
\usepackage{caption}
\usepackage{algorithm}
\usepackage{newfloat}
\usepackage{listings}
\DeclareCaptionStyle{ruled}{labelfont=normalfont,labelsep=colon,strut=off}
\floatstyle{ruled}
\newfloat{listing}{tb}{lst}{}
\floatname{listing}{Listing}
\usepackage{booktabs}
\usepackage{array}
\usepackage{amsmath}
\usepackage{tikz}
\usetikzlibrary{positioning,arrows.meta,fit,shapes.geometric}
\usepackage{colortbl}
\definecolor{thiswork}{HTML}{EAF2FB}
\definecolor{codekw}{HTML}{104281}
\definecolor{codecomment}{HTML}{6B6A66}
\newcommand{\tool}{\textsf{Refit}}

\title{\tool: LLM-Driven Adaptation of MAPF Algorithms\\to New Agent Models}
\author{
    Eyal Weiss\textsuperscript{\rm 1}\corresponding,
    Yulun Zhang\textsuperscript{\rm 1}\equalcontrib,
    Philip Huang\textsuperscript{\rm 1}\equalcontrib,
    He Jiang\textsuperscript{\rm 1}\equalcontrib,
    Jiaoyang Li\textsuperscript{\rm 1}
}
\affiliations{
    \textsuperscript{\rm 1}Carnegie Mellon University\\
    eyalw@andrew.cmu.edu, yulunzhang@cmu.edu, yizhouhu@andrew.cmu.edu,\\
    hej2@andrew.cmu.edu, jiaoyangli@cmu.edu
}

\begin{document}

\maketitle

\begin{abstract}
Multi-agent path finding (MAPF) algorithms assume agents that occupy one cell, whereas warehouse robots differ in
size, occupy several cells and sweep cells as they turn. So far, each new agent model has required adapting the
algorithms by hand. In this paper, we present \tool, which automates this adaptation: given an implementation of a MAPF
algorithm with one decision function left open and code that models the agents, a large language model (LLM) writes
that function inside a fixed evolutionary loop. \tool{} can in principle build on any MAPF algorithm whose decisions are made by such a function and on any agent
model and fleet that the code describes, and the functions it writes can
exploit properties of the agents, such as their sizes, that the original algorithm ignores. We applied \tool{} to several
MAPF algorithms and warehouse agent models, one of them held out during development. In every setting, the best planner
it produced matches or outperforms the strongest planners available for these agents in success rate, published
or adapted by hand;
only our tuned hand adaptation of MAPF-LNS2 is stronger, on small fleets. An LLM from a second model family achieves
similar success rates per run on average, though lower ones after \tool{} picks among its runs. Still, these planners leave room for progress: \tool's loop is deliberately
constrained and costs tens of dollars per adaptation, and a less restricted search with more time, computation and
tokens may go further.
\end{abstract}

\section{Introduction}
\label{sec:intro}

\begin{figure}[t]
\centering
\includegraphics[width=\columnwidth]{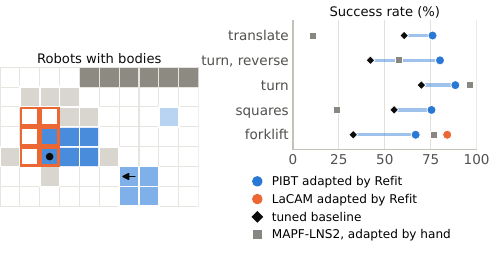}
\caption{Left: a forklift-like body (blue) turns about a rear cell to a new pose (orange outline) and sweeps the gray
cells, next to a $2\times2$ body moving forward, a $1\times1$ agent and a shelf (dark gray). Right: the share of
instances known to be solvable that each planner solves, for PIBT as adapted by \tool, for a tuned baseline (a hybrid
of prioritized planning and PIBT), for our hand adaptation of MAPF-LNS2, and for forklifts also for LaCAM as adapted by \tool, the best planner there, in five agent models: bodies that translate, that turn with and without reversing, square bodies, and
forklift-like bodies (Section~\ref{sec:problem}; target density, Section~\ref{sec:setup}).}
\label{fig:teaser}
\end{figure}

Multi-agent path finding (MAPF) asks for collision-free paths that take a team of agents to their goals
\citep{stern2019mapf}. Scalable MAPF algorithms, such as PIBT \citep{okumura2022pibt}, LaCAM
\citep{okumura2023lacam,okumura2023lacamstar}, prioritized planning \citep{erdmann1987multiple,silver2005cooperative},
and large neighborhood search \citep{li2021lns,li2022lns2}, assume point agents that occupy one cell and move one cell
per step. However, warehouse robots do not fit this model. Pallet carriers and forklifts of different sizes occupy
several cells, turn in place, and sweep through neighboring cells as they turn (Figure~\ref{fig:teaser}, left).

Each new agent model has so far required adapting algorithms by hand, usually in a paper of its own. Examples include conflict-based search (CBS) for large agents \citep{li2019largeagents}, PIBT for square multi-cell agents (MD-PIBT, \citealp{jiang2026mdpibt}), LaCAM for large agents \citep{yao2024layeredla}, and four algorithms adapted to automated guided vehicles \citep{nagai2026mawpf}. Each adaptation is a research effort because these algorithms rest on single-cell agents. In
PIBT, for example, an agent that needs an occupied cell passes its priority to the occupant, which moves away and
thereby frees exactly that cell. An agent with a body may need several cells at once, held by several agents, and a
turn sweeps cells that neither its start nor its end pose occupies. The rules that prevent collisions must then be
redesigned for each agent model, and the guarantees built on them re-proved or given up
\citep{li2019largeagents,jiang2026mdpibt}.

This raises the following question: Can the adaptation of a MAPF algorithm to a new agent model be automated? LLMs that
write code inside an evolutionary search have improved on known results in mathematics and computer science
\citep{romeraparedes2024funsearch,novikov2025alphaevolve} and found heuristics for combinatorial optimization
\citep{liu2024eoh,ye2024reevo}. Adapting an algorithm's decision rule is a similar code-writing task, and its result
can be checked automatically, by running the planner on instances and validating the plans. We therefore present
\tool, a tool that performs this adaptation with a large language model (LLM). 

\tool{} takes two inputs, both written once. The first is code that describes the agent model, namely each body's moves and the cells that it occupies in each pose and during each move. The second is a basic implementation of a MAPF algorithm on this code, in which one function makes the algorithm's central decision, e.g., PIBT's choice of the agents' next moves. With the original rule of PIBT or LaCAM in that function, it returns valid plans but solves few instances. It is easy to write, since it only has to be valid, not good: with the validator as a check, strong LLMs such as the ones we use typically write one quickly (Section~\ref{sec:planner}). \tool{} replaces the rule for a given agent model: an LLM rewrites the function in a fixed evolutionary search with no human in the loop, and a validator checks every plan. The function may call two planning primitives built on the same code, a reservation table and a low-level planner (here space-time A*; \citealp{silver2005cooperative}), so it can, e.g., plan paths over many timesteps where PIBT's rule looks one timestep ahead. Nothing else is specific to an algorithm or an agent model, so \tool{} applies in principle to any MAPF algorithm whose central decision can be put in such a function, and to every agent model and fleet that the code can describe. Because the function sees the agent model, it can also
use properties of the agents that the original algorithm ignores, such as their sizes.

For three of our five agent models, no scalable planner has been published. The strongest planners available for
these agents are therefore the published planners that fit them partly and our own planners, which we tuned per agent model. In every agent model, the best planner that \tool{} produces matches or outperforms them in success rate on our benchmark, except our tuned
hand adaptation of MAPF-LNS2 \citep{li2022lns2} on small fleets. For example, PIBT as adapted by \tool{} solves 15 to 38 percentage points
more instances than our tuned hybrid of prioritized planning and PIBT (Figure~\ref{fig:teaser}, right). These planners
do not saturate the problem, however. \tool's loop has a small, capped budget (at most 80 programs per run), and an adaptation costs tens of dollars of LLM use. A search with more time, computation and tokens may well find better
planners (Section~\ref{sec:discussion}).

\paragraph{Contributions.}
The contributions of this paper are threefold. (i) We present \tool{} (Section~\ref{sec:tool}). Its evolutionary loop
follows FunSearch and EoH \citep{romeraparedes2024funsearch,liu2024eoh}. What is new is the task and a design that is specific to neither an algorithm nor an agent model, in which the open function may call planning primitives built on the
code that describes the agents, and every output is checked. (ii) We evaluate \tool, with all parameters fixed, on 13 combinations of three algorithms and five agent models (PIBT in all five, the others in four). One agent model was held out during development, and we used LLMs from two model families
(Sections~\ref{sec:setup} and~\ref{sec:results}); per run, the two LLMs reach similar success rates on average. (iii) We analyze what the evolved programs do and what \tool{} needs.
The programs plan paths for as many agents as they can, repair the plan when it breaks, and use the agents' sizes (Section~\ref{sec:insights}).

\section{Large-Agent MAPF}
\label{sec:problem}

This section defines the MAPF variant that we study, in which agents have rectangular bodies that may turn, and the
five agent models of our experiments.

\begin{figure}[t]
\centering
\includegraphics[width=\columnwidth]{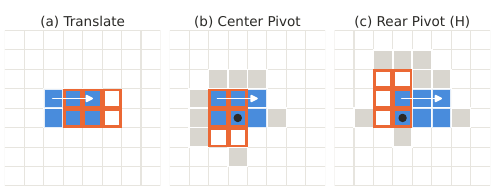}
\caption{A $3\times2$ body before a move (blue), after it (orange outline) and the cells it sweeps while turning
(gray). The dot is the pivot, and cells in both footprints are blue with an orange outline. (a) Motion model 1
translates. (b) Motion model 2 turns by $90^\circ$ about the default pivot. (c) H turns about the center of a rear
corner cell. Footprints and sweeps are drawn by the code that the planners and the validator use.}
\label{fig:geometry}
\end{figure}

\paragraph{Agents and Motion.}
Each agent has a rectangular body of $\ell\times w$ cells (length $\ell$ along its heading and width $w$) that turns
about a point called its \emph{pivot}. By default, the pivot is the body's center or the center of the cell nearest to
it. A \emph{pose} $(x, y, h)$ gives the pivot's cell $(x, y)$ and one of four headings $h$. Agents move in synchronous
steps. In \emph{motion model 1}, an agent waits or translates by one cell in one of four directions. In \emph{motion
model 2}, an agent waits, moves one cell forward along its heading, or turns by $90^\circ$ about its pivot
(Figure~\ref{fig:geometry}), and some variants also allow backward moves. A turn occupies every cell whose interior
meets the area that the body sweeps during the rotation. Agents occupy their body cells at every step and their swept
cells during a turn, and two agents may never overlap. An agent may enter a cell that another agent leaves in the same
step, called \emph{following}, unless either agent turns. Thus agents may move along a cycle, but two agents may not swap cells.

\paragraph{Instances and Solutions.}
An instance consists of a grid map, whose cells are free or blocked, and a fleet of agents, each with a body, a start
pose and a goal cell. A \emph{plan} moves every agent from its start pose until its pivot reaches its goal cell, in any
heading, where the agent can stay. A planner \emph{solves} an instance if it returns such a plan within a given time
limit and memory cap, and its \emph{success rate} on a set of instances is the share of them that it solves. The cost
of a plan is its \emph{sum of costs} (SoC), i.e., the sum over agents of each agent's arrival time, the last timestep at which it moves.

\paragraph{Agent Models.}
An \emph{agent model} fixes the agents' bodies and moves: for each body, the set $A(s)$ of moves allowed from a pose $s$, the set $R(s)$ of cells that the body occupies in $s$ and the set $R(s,a)$ of cells that it occupies during a move $a\in A(s)$, including those that a turn sweeps, together with rules such as following. The \emph{geometry code} computes $A$ and $R$, and every part of \tool{} that depends on the agent model uses it only through this code. Our implementation supports rectangular bodies that turn
about the center of a cell or a cell corner, four headings, and the moves of motion models 1 and 2. We study five agent
models, called \emph{settings} (Figure~\ref{fig:geometry}). S1 uses motion model 1 with a mixed fleet of $2\times2$,
$3\times2$ and $1\times1$ bodies. S2 and S3 use motion model 2 with the same mixed fleet, with and without backward
moves. R (for \emph{reference}) uses motion model 1 with square bodies only ($2\times2$, $3\times3$ and $1\times1$),
the model class that MD-PIBT \citep{jiang2026mdpibt} handles. H (for \emph{held out}) uses motion model 2 with backward
moves and turns $2\times2$ and $3\times2$ bodies about the center of a rear corner cell, like a forklift.

\section{Related Work}
\label{sec:related}

\paragraph{MAPF Algorithms.}
MAPF algorithms trade solution quality for scalability. Optimal and bounded-suboptimal search, such as CBS
\citep{sharon2015cbs}, guarantees the quality of its solutions but handles fewer agents. Prioritized planning
\citep{erdmann1987multiple,silver2005cooperative} plans the agents one at a time, and large neighborhood search
\citep{li2021lns,li2022lns2} improves or repairs a plan by replanning small groups of agents. PIBT
\citep{okumura2022pibt} and LaCAM \citep{okumura2023lacam} decide the agents' moves one timestep or one joint
configuration at a time and scale to thousands of agents. Local guidance \citep{arita2026localguidance} steers PIBT
inside LaCAM with short space-time paths planned one agent at a time with soft collision penalties. Other work learns
single components of these solvers, such as neighborhoods, priority orders or guidance graphs
\citep{huang2022mllns,zhang2022learningpriority,wang2023synthesizing,zhang2024ggo}, for a given agent model, or learns
policies that choose the agents' moves \citep{sartoretti2019primal,jiang2025sillm}. \tool{} applies to algorithms
whose decisions are made by code inside a fixed procedure, code that an LLM can rewrite and whose output can be
checked. We chose PIBT and LaCAM because they are among the most scalable of these algorithms. Open functions in prioritized planning (the priority order) and in LNS (the choice of neighborhood) gave no gain in small experiments early in development, because their defaults left little room for improvement. \tool{} does not apply to learned policies, which would be retrained for a new
agent model rather than rewritten.

\paragraph{MAPF for Large and Rotating Agents.}
Methods designed by hand for agents with bodies or turns adapt CBS \citep{li2019largeagents,atzmon2020gmapf}, PIBT
\citep{jiang2026mdpibt,chakravarty2026hetpibt,yukhnevich2026epibt}, LaCAM inside a layered decomposition
\citep{yao2024layeredla}, prioritized planning \citep{yakovlev2019differential}, or several algorithms at once
\citep{nagai2026mawpf} (Table~\ref{tab:largeagents} in the appendix lists them). In MD-PIBT, layered LA-MAPF and the prioritized planner of \citet{yakovlev2019differential}, the agents' sizes enter the collision checks and feasibility, but the priority orders have no explicit size term and use distances, waiting times or dependencies. No
scalable algorithm has been published for multi-cell bodies that turn and sweep cells on grids, our settings S2, S3 and
H. There, the only grid planners are the solvers of large-agent MAPF (LA-MAPF) \citep{yao2024layeredla}, which we ran on S1 and on samples of these settings (Section~\ref{sec:setup}). All these algorithms were designed by hand, unlike our automated adaptation.

\paragraph{LLM-Driven Algorithm Design.}
LLMs that write code inside an evolutionary search have evolved functions of fixed programs, as in FunSearch \citep{romeraparedes2024funsearch}, and heuristics for combinatorial optimization, as in EoH (Evolution of Heuristics) and ReEvo \citep{liu2024eoh,ye2024reevo}, and later systems do so at larger scale, with fewer samples, or with autonomous LLM agents \citep{novikov2025alphaevolve,lange2025shinkaevolve,qu2026coral}. Other work uses an LLM to write a component inside an existing solver, for SAT
\citep{sun2024autosat,luo2026aesat} and for classical planning \citep{correa2025classical,gestrin2026evolved}, to adapt an existing solver to new problem variants \citep{li2025ars}, or to evolve new variants of an existing algorithm family \citep{li2026multiagentlearning}; \citet{liu2024survey}
survey this line of work. Our checks, our ablation of the planning primitives and our per-run reporting answer three of its findings, namely that an LLM may need scaffolding that checks constraints \citep{quan2025packing}, that the search space can matter more than the search algorithm \citep{gideoni2026simple}, and that results vary across runs \citep{zhang2024understanding,oved2026illusion}.  Closest to ours in domain are two works that use
LLM agents, i.e., LLMs that edit code on their own (not to be confused with the agents of MAPF), to improve MAPF
planners offline. In Late Autumn, \citet{tang2026lateautumn} let them edit a whole planner for lifelong MAPF to specialize it to one
warehouse site, and \citet{eder2026policysearch} steer them to build a planner for warehouse agents whose shapes and
swept volumes are modeled in continuous space. Our work differs from both in what is automated and how it is evaluated.
Here, a fixed loop with no human in it rewrites one function of an existing planner, we report every run of every combination of setting and algorithm, and we ran \tool{} on an agent model that it was not designed on. Appendix~\ref{app:closest} compares the three works.

\section{\tool}
\label{sec:tool}

\begin{figure*}[t]
\centering
\begin{tikzpicture}[x=1mm, y=1mm, font=\scriptsize,
    arr/.style={-{Stealth[length=1.6mm]}, semithick, draw=black!70},
    frame/.style={draw=#1!45, fill=#1!4, rounded corners=3pt},
    card/.style={draw=#1!60!black, fill=#1!10, rounded corners=2pt, semithick},
    card/.default=gray,
    given/.style={draw=black!55, fill=black!2, dashed, rounded corners=2pt},
    lbl/.style={font=\scriptsize\bfseries, text=black!70, anchor=west},
    ttl/.style={font=\small\bfseries, anchor=west},
    txt/.style={align=center, font=\scriptsize, inner sep=0pt,
        execute at begin node={\hyphenpenalty=10000\exhyphenpenalty=10000}},
    pics/icdoc/.style={code={
        \draw[fill=white, draw=#1, line width=0.4pt] (0,0) -- (0,5) -- (2.8,5) -- (3.8,4) -- (3.8,0) -- cycle;
        \draw[draw=#1, line width=0.4pt] (2.8,5) -- (2.8,4) -- (3.8,4);
        \foreach \y in {1.1,2.1,3.1} \draw[draw=#1, line width=0.35pt] (0.6,\y) -- (3.0,\y);}},
    pics/iccode/.style={code={
        \draw[fill=white, draw=blue!60!black, line width=0.4pt] (0,0) -- (0,5) -- (3.2,5) -- (4.4,3.8) -- (4.4,0) -- cycle;
        \draw[draw=blue!60!black, line width=0.4pt] (3.2,5) -- (3.2,3.8) -- (4.4,3.8);
        \node[font=\tiny\ttfamily\bfseries, text=blue!60!black, inner sep=0] at (2.1,1.9) {</>};}},
    pics/icstack/.style={code={
        \pic at (1.6,-0.8) {icdoc=black!55}; \pic at (0.8,-0.4) {icdoc=black!55}; \pic at (0,0) {icdoc=black!55};}},
    pics/icchip/.style={code={
        \foreach \t in {1.2,2.5,3.8} {
          \draw[black!60, line width=0.45pt] (\t,0) -- (\t,-0.7) (\t,5) -- (\t,5.7) (0,\t) -- (-0.7,\t) (5,\t) -- (5.7,\t);}
        \draw[fill=blue!25, draw=blue!55!black, rounded corners=0.6pt, line width=0.5pt] (0,0) rectangle (5,5);
        \node[font=\tiny\bfseries, text=blue!45!black, inner sep=0] at (2.5,2.5) {LLM};}},
    pics/icgear/.style={code={
        \node[star, star points=9, star point ratio=1.32, fill=black!30, draw=black!65, line width=0.4pt,
              minimum size=5.4mm, inner sep=0pt] at (2.7,2.7) {};
        \draw[fill=white, draw=black!65, line width=0.4pt] (2.7,2.7) circle (0.75);}},
    pics/icbody/.style={code={
        \draw[step=1, black!25, line width=0.25pt] (0,0) grid (6,5);
        \fill[black!22] (3,3) rectangle (4,4) (3,1) rectangle (4,2);
        \fill[blue!55] (1,1) rectangle (3,4);
        \draw[orange!85!black, line width=0.6pt] (1,1) rectangle (4,3);
        \fill[black] (2,2.5) circle (0.28);
        \fill[black!70] (5,0) rectangle (6,2);}},
    pics/icgrids/.style={code={
        \draw[step=1, black!25, line width=0.25pt] (0,0) grid (6,5);
        \fill[blue!55] (0,3) rectangle (2,5); \fill[orange!70] (3,1) rectangle (4,3); \fill[green!50!black!60] (5,4) rectangle (6,5);
        \fill[black!70] (2,0) rectangle (3,2) (4,3) rectangle (5,4);}},
    pics/ictable/.style={code={
        \draw[step=1, black!30, line width=0.25pt] (0,0) grid (6,4);
        \fill[blue!45] (0,0) rectangle (1,1) (1,1) rectangle (2,2) (2,2) rectangle (3,3);
        \fill[orange!60] (5,0) rectangle (6,1) (4,1) rectangle (5,2) (4,2) rectangle (5,3);
        \draw[-{Stealth[length=0.9mm]}, black!60, line width=0.35pt] (-0.6,0) -- (-0.6,4.2) node[left, font=\tiny, inner sep=0.4pt] {$t$};}},
    pics/icshield/.style={code={
        \draw[fill=green!14, draw=green!40!black, line width=0.5pt]
          (0,4.4) -- (2.4,5.2) -- (4.8,4.4) .. controls (4.8,1.8) .. (2.4,0) .. controls (0,1.8) .. (0,4.4) -- cycle;
        \draw[green!40!black, line width=0.8pt] (1.2,2.7) -- (2.1,1.7) -- (3.7,3.6);}},
    pics/icfunnel/.style={code={
        \draw[fill=blue!12, draw=blue!55!black, line width=0.45pt] (0,5) -- (5,5) -- (3.1,2.2) -- (3.1,0) -- (1.9,0.6) -- (1.9,2.2) -- cycle;}},
    pics/icthree/.style={code={
        \pic at (0,0) {icdoc=black!45}; \pic at (4.6,0) {icdoc=blue!60!black}; \pic at (9.2,0) {icdoc=black!45};
        \draw[blue!60!black, line width=0.7pt, rounded corners=0.8pt] (4.2,-0.5) rectangle (8.8,5.5);}},
    pics/icmedal/.style={code={
        \fill[blue!40] (1.4,2.6) -- (0.6,5.4) -- (2.0,5.4) -- (2.7,3.4) -- cycle (4.0,2.6) -- (4.8,5.4) -- (3.4,5.4) -- (2.7,3.4) -- cycle;
        \node[star, star points=5, star point ratio=2.1, fill=yellow!70, draw=orange!75!black, line width=0.4pt,
              minimum size=4.6mm, inner sep=0pt] at (2.7,1.9) {};}},
]
\node[ttl] at (0,70) {(a) The adapted planner};
\draw[given] (0,56) rectangle (33,66);
\pic at (1.8,58.5) {icbody};
\node[txt, text width=22mm] at (21.3,61) {\textbf{Given:} agent model\\(geometry code)};
\draw[given] (37,56) rectangle (70,66);
\pic at (39.5,58.3) {icgear};
\node[txt, text width=22mm] at (57.5,61) {\textbf{Given:} host,\\with its port};
\draw[frame=gray] (0,12) rectangle (70,52);
\node[lbl] at (1.2,49.8) {Planner = host + program};
\draw[card] (1.5,23) rectangle (17.5,42);
\pic at (6.8,35.2) {icgear};
\node[txt, text width=15mm] at (9.5,29.2) {Host's search\\(fixed)};
\draw[card=blue] (25.5,23) rectangle (41.5,42);
\pic at (31.3,35.2) {iccode};
\node[txt, text width=15mm] at (33.5,29.2) {\textbf{Slot:} evolved\\program};
\draw[card=green] (49.5,23) rectangle (68.5,42);
\pic at (56.6,35.3) {icshield};
\node[txt, text width=18mm] at (59,29.2) {Contract check\\(else: port's\\program)};
\draw[arr] (17.5,32) -- node[above, font=\tiny] {call} (25.5,32);
\draw[arr] (41.5,32) -- node[above, font=\tiny] {output} (49.5,32);
\draw[arr] (59,42) -- (59,46.8) -- node[below, font=\tiny] {next step} (9.5,46.8) -- (9.5,42);
\draw[card] (5,13.2) rectangle (65,20);
\pic at (9,14.3) {ictable};
\node[txt, anchor=west] at (17,16.6) {\textbf{Toolbox:} reservation table, low-level planner};
\draw[arr, {Stealth[length=1.4mm]}-{Stealth[length=1.4mm]}] (33.5,23) -- (33.5,20);
\draw[arr, dashed] (16.5,56) -- (16.5,52);
\draw[arr, dashed] (53.5,56) -- (53.5,52);
\draw[card=green] (4,0) rectangle (66,8);
\pic at (7,1.3) {icshield};
\node[txt, text width=52mm, anchor=west] at (13.5,4) {\textbf{Validator:} legal moves, no collisions,\\every agent at its goal};
\draw[arr] (62,12) -- node[left, font=\tiny] {plan} (62,8);
\node[ttl] at (77,70) {(b) The loop and the output};
\draw[frame=blue] (77,28) rectangle (177,66);
\node[lbl] at (78.2,63.8) {One run ($g_{\min}$ to $g_{\max}$ generations)};
\draw[card=blue] (80,38) rectangle (110,60);
\pic at (92.5,52.4) {icchip};
\node[txt, text width=29mm] at (95,44.7) {\textbf{LLM} writes $m$ programs\\(improve, combine,\\explore, simplify)};
\draw[card] (114,38) rectangle (144,60);
\pic at (126,52.2) {icgrids};
\node[txt, text width=29mm] at (129,44.7) {Planner runs each\\program on $n$\\training instances};
\draw[card] (148,38) rectangle (175,60);
\pic at (158.8,53) {icstack};
\node[txt, text width=26mm] at (161.5,44.7) {\textbf{Population:}\\programs, scores,\\worst instances};
\draw[arr] (110,49) -- (114,49);
\draw[arr] (144,49) -- (148,49);
\draw[arr] (161.5,38) -- (161.5,32.5) -- node[above, font=\scriptsize\itshape] {feedback: parents' code, scores and worst instances} (95,32.5) -- (95,38);
\draw[frame=gray] (77,0) rectangle (177,23);
\node[lbl, anchor=east] at (175.8,20.8) {The output of \tool};
\draw[card=blue] (80,1.5) rectangle (110,18);
\pic at (92.5,10.8) {icfunnel};
\node[txt, text width=29mm] at (95,6) {Per run: select one\\program (validation)};
\draw[card=blue] (114,1.5) rectangle (144,18);
\pic at (122.4,11) {icthree};
\node[txt, text width=29mm] at (129,6) {Pick 1 of $K$ runs\\(common validation)};
\draw[card=blue] (148,1.5) rectangle (175,18);
\pic at (158.8,10.2) {icmedal};
\node[txt, text width=26mm] at (161.5,6) {\textbf{Output:}\\adapted planner};
\draw[arr] (110,9.8) -- (114,9.8);
\draw[arr] (144,9.8) -- (148,9.8);
\draw[arr] (95,28) -- (95,18);
\end{tikzpicture}
\caption{Overview of \tool. (a) The adapted planner. Its two inputs are given: the agent model, as geometry code, and a
host with its port. The host runs the algorithm's fixed search and calls the slot, whose evolved program may use the
toolbox. The host checks every output against the slot's contract and otherwise uses the port's program, and the
validator checks the returned plan. (b) The loop and the output. In each run, the LLM writes programs in an
evolutionary loop with feedback from the training instances. Each run selects one program on validation instances,
and the output is the run whose program solves the most common validation instances.}
\label{fig:tool}
\end{figure*}
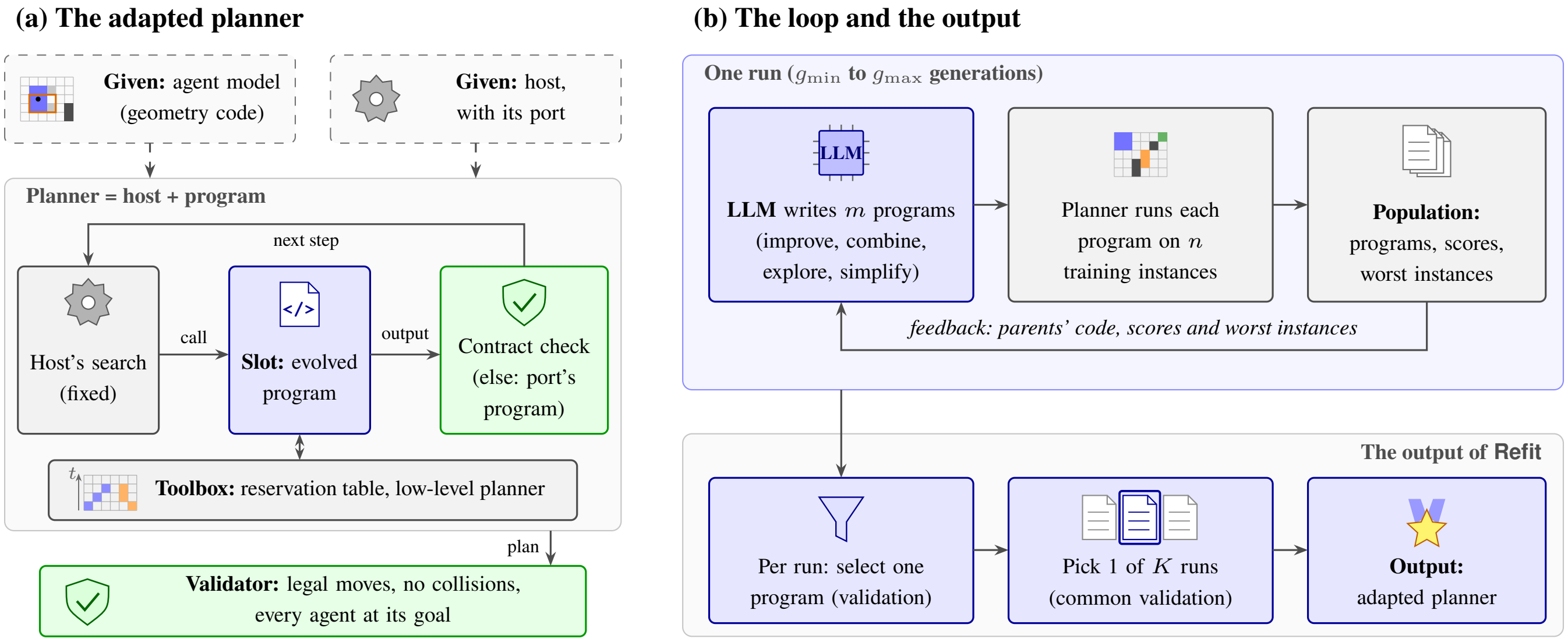

\tool{} has two parts (Figure~\ref{fig:tool}), the adapted planner and the loop in which an LLM writes the planner's open function, with the selection of the output.

\paragraph{Terms.}
An \emph{algorithm} is a published MAPF method, such as PIBT or LaCAM. A \emph{host} is our implementation of an
algorithm's fixed part on top of the geometry code, e.g., LaCAM's search over joint configurations, which calls one
function, the \emph{slot}, for the decision that \tool{} rewrites. A \emph{program} is code that implements the slot.
A \emph{planner} is a host together with a program, i.e., a complete MAPF solver. The \emph{port} of an algorithm is
the planner whose program is the algorithm's own decision rule extended directly to the agent model, and an
\emph{adapted planner} is a host with a program written by \tool. A \emph{run} is one execution of \tool's loop, and a
\emph{request} is one call to the LLM, which returns one program.

\subsection{The Adapted Planner}
\label{sec:planner}

\paragraph{What \tool{} Needs.}
The user supplies two inputs: (1) the geometry code (Section~\ref{sec:problem}) and (2) a host for each algorithm. A host is written once per algorithm, not per agent model, since it takes all moves and cells from that code. It comes with its slot, a
\emph{contract} that states which outputs of the slot are valid, and the port's program, which also serves as the start of every run. Writing a host with its port is easy, also for an LLM, since the port need only be valid, which the validator checks: an LLM coding assistant (Claude Code) wrote ours under our direction, a few hundred lines of Python each. \tool{} adds (3) a \emph{toolbox} of two planning primitives and (4) a validator (both below; interfaces in Appendix~\ref{app:recipe}), which also compute collisions from $R$, so only the geometry code changes with the agent model. To adapt a new algorithm, one writes its host and chooses
its slot. To adapt the algorithms to a new agent model, one describes it in the geometry code, and the hosts with their ports, the toolbox, the validator and the loop run unchanged. 

\paragraph{The Three Hosts.}
We use three hosts and chose each host's slot by hand, once. (i) PIBT plans one timestep at a time
\citep{okumura2022pibt}. Agents choose their moves in priority order, and an agent that needs an occupied cell passes its priority to the occupant and pushes it, i.e., the occupant moves first, with backtracking when the occupant cannot move. The slot is this
step, which computes every agent's next pose from the current poses, and the port's step is PIBT's step extended to
bodies and turns. (ii) LaCAM searches over joint configurations of all agents \citep{okumura2023lacam} and generates
each successor configuration with a configuration generator, by default PIBT's step. The slot is this generator, and
the port's generator is the PIBT port's step. (iii) \texttt{pp\_pibt} is our own hybrid, with which we test whether
\tool{} improves a planner whose decision rule was already written for these agents. It plans paths by prioritized planning (one agent at a time, around the paths planned before), and PIBT's step then moves the agents along their paths. It replans when an agent is off its path, and periodically while some agents have no path. The slot decides when to replan, which agents, and in what order. We wrote
\texttt{pp\_pibt} from the best program of an earlier evolution run
(Appendix~\ref{app:closest}).

\paragraph{The Toolbox.}
The slot code receives a read-only view of the instance and of the agents' poses, bodies and areas, and it may call two planning primitives of the host, the toolbox. The first is a reservation table, which stores the paths of planned agents and answers whether a given agent can make a given move at a given timestep without colliding with them, turns included. The second is a low-level planner, which takes a table, an agent and a start pose and returns a shortest path to the agent's goal that collides with no stored path, if it finds one. Ours is space-time A* \citep{silver2005cooperative}, and another single-agent planner could take its place. These are the two components of prioritized planning.  The toolbox
is part of our hosts, not of the published PIBT or LaCAM, so an evolved program can turn its host into a different
planner from the algorithm that it started from, and this is what happens (Section~\ref{sec:insights}). The labels
PIBT and LaCAM therefore name the host and the start program, not the resulting planner.

\paragraph{Checks.}
Two checks ensure that every returned plan is valid, unless a program tampers with them, which none of ours does (Appendix~\ref{app:recipe}, with a static check of each program). First, the host checks every output of
the slot code against the slot's contract. In PIBT and LaCAM, the contract requires each proposed pose to be one legal
move from the agent's current pose and free of collisions with the agents already moved in that step. If the code
raises an error or breaks the contract, the host uses the port's program for that step instead, so a wrong program can
lower the success rate but cannot produce an invalid plan. Second, a validator takes the instance and the returned plan and accepts it only if all agents reach their goals by allowed moves without collisions, computed from $A$ and $R$ independently of the slot code.

\subsection{The Loop and the Output}
\label{sec:loop}

\paragraph{The Loop.}
A run evolves programs for one host in one setting. It keeps a population of programs, which at first holds only the
port's program, and proceeds in generations. In each generation, the LLM receives $m$ requests. Each request asks for
one new program, built from one to three programs of the population (its parents) with one of four operators drawn with probabilities $\mathbf{w}$, namely
improve, combine, explore (a new idea), and simplify, which correspond to four of EoH's five operators
\citep{liu2024eoh}. A request shows the parents' code and scores, and for improve and simplify also the parent's
worst training instances. Programs are scored on $n$ \emph{training instances}, some of which are replaced by new ones each
generation. A program's score is the mean, over the training instances, of $(\mathrm{LB}/\mathrm{SoC})^{\gamma}$ for each
solved instance and of zero for each unsolved one (plus a tiny credit for partial progress, meant to break ties), where LB is a lower bound on the SoC (Section~\ref{sec:setup}).
Thus solving more instances raises the score, and so do cheaper plans, more so for larger $\gamma$. A run stops after $g_{\min}$ to $g_{\max}$ generations, by a rule fixed in advance. After generation $g_{\min}$, it continues only while its best program's score on instances held out from training has risen recently (Appendix~\ref{app:recipe}). These limits are a budget of at
most $m\,g_{\max}$ programs per run, not a sign that the search has converged.

\paragraph{Selecting the Output.}
After a run, the start program, the best program of every generation and the best programs by training score are
run on $n_v$ validation instances on separate maps. A fixed rule picks one of them. It first finds the program that solves
the most instances. Among the programs not significantly below it, by an exact McNemar test \citep{mcnemar1947}, a
paired test for outcomes such as solved or not solved, the rule picks the one with the cheapest plans and then the
fastest. Because the outcome of a run varies (Section~\ref{sec:results}), \tool{} makes $K$ runs for each setting and
algorithm, a \emph{setting--algorithm pair}, and returns the run whose program solves the most common validation instances, the same for all runs. The pick uses validation instances only.

\section{Experimental Setup}
\label{sec:setup}

We tested whether \tool{} adapts the three algorithms to the five settings (PIBT only in R, which serves the comparison with MD-PIBT, a variant of PIBT), with two LLMs, and how
its outputs compare with baselines in success rate, solution cost and runtime.

\paragraph{Benchmark.}
We tested the five settings on $32\times32$ grids (Table~\ref{tab:settings}). S1--S3 are the main settings.  H tests the procedure on an agent model that it was not developed on. \tool{} was first run on H, with H's own training and validation instances, after its parameters were fixed. Fleets mix $2\times2$, $3\times2$ and $1\times1$ bodies in the ratio 2:1:4 ($2\times2$, $3\times3$ and
$1\times1$ in R). We used nine map types and four task structures. In each setting, two map types and one structure
(stations) are held out of training. For each setting and map type, the \emph{target density} is the largest density
at which the best of three simple baselines solves 30--85\% of the instances within 60\,s, and \tool{} played no part
in setting the densities. The test also uses one density step below the target and one above. It has 15 instances per
combination of map type, task structure and density, which gives 360--540 instances per density and setting.
Appendix~\ref{app:details} gives the map types, task structures and instance generation.

\begin{table}[t]
\centering
\small
\begin{tabular}{l l l r}
\toprule
Setting & Motion & Bodies & Agents \\
\midrule
S1 & model 1 & mixed & 12--180 \\
S2 & model 2 + backward & mixed & 8--75 \\
S3 & model 2, forward only & mixed & 4--36 \\
R & model 1 & squares & 16--160 \\
H & model 2 + backward, rear pivot & mixed & 26--70 \\
\bottomrule
\end{tabular}
\caption{The five settings (H is held out during development). The last column gives the range of agent counts at
the target densities of the map types.}
\label{tab:settings}
\end{table}

\paragraph{The Fixed Version (v1).}
All results use one version of \tool, v1, with $m=4$, $\mathbf{w}=(0.5,0.2,0.2,0.1)$, $n=60$, $\gamma=3$, $g_{\min}=10$, $g_{\max}=20$, $n_v=50$ and $K=3$; Appendix~\ref{app:recipe} gives the remaining values. We set them by trial and error before the tests (the pick among runs later), not per setting or algorithm, and do not claim that they are fundamental or the best configuration of \tool. The ablations, the sampling baseline
and the second LLM each change one part of v1. We report all algorithms, and where we name the better of the PIBT and
LaCAM outputs in a setting, the choice is made by test results.

\paragraph{LLMs.}
v1 uses Claude Opus~5.5 (\texttt{claude-opus-5-5}) with high reasoning effort, through the Claude Code command-line
interface (its version was not recorded). The second LLM is GPT-6.2 Sol (\texttt{gpt-6.2-sol}) with high reasoning effort, through the Codex
command-line interface (version 0.166.0), and nothing else changes. Both run with their tools turned off and a fresh
session per request, and neither interface lets the caller set sampling parameters, so the providers' defaults apply.
Each request holds a system prompt (the problem, the host, the slot's contract and the toolbox) and a user prompt (the
parents' code and scores, the failures, and one operator's instruction). Appendix~\ref{app:prompts} reproduces them. The code, the maps and instance specifications, all programs and results, and every logged request and response are available at \url{https://github.com/eyal-weiss/refit}.

\paragraph{Implementation and Hardware.}
Our code runs in Python 3.12 with NumPy 2.5, with the reservation table and the space-time searches in C++, and the published methods run their authors' code (MD-PIBT at commit 650da4d, LayeredMAPF at 76983c7 and a2b22fc). All tests,
tuning and validation runs, and the evaluation inside training runs, ran on two shared servers, with an AMD Ryzen
Threadripper 3990X (64 cores, 188\,GB of memory, Ubuntu 24.04) and a Threadripper 7980X (64 cores, 251\,GB, Ubuntu
20.04). A
laptop sent the LLM requests and ran the LA-MAPF decomposition sample below.

\paragraph{Limits.}
Every planner had 120\,s of wall-clock time for its search and 3\,GB of memory per test instance (Appendix~\ref{app:details}). \tool's training and validation use
60\,s per instance.

\paragraph{Baselines.}
We compared \tool's outputs first with (i) the ports of PIBT and LaCAM. The ports solve few instances, so beating them shows only that an
adaptation took place. To show whether an adapted planner is also competitive, we compared it with reference planners,
which implement other algorithms and include the strongest planners that we have for these agents. They are (ii)
prioritized planning (PP) with restarts; (iii) \texttt{pp\_pibt} with parameters tuned per setting, the reference for
our paired comparisons; (iv) our large-agent port of MAPF-LNS2 \citep{li2022lns2}, called the \emph{LNS2 port}, tuned
per setting in the same way; and (v) published methods. The LNS2 port uses a space-time A* that minimizes collisions instead of
SIPPS (Appendix~\ref{app:details}). The published methods are MD-PIBT \citep{jiang2026mdpibt} in R and, in S1 and on samples of S2, S3 and H,
LA-CBS, LA-CBSH2-RTC and LA-LaCAM \citep{yao2024layeredla}, the large-agent versions of CBS, of CBS with heuristics and
symmetry reasoning \citep{li2021cbsh2rtc} and of LaCAM. On a sample of 108 S1 instances, we also ran CBS and LaCAM
inside two decompositions, Layered LA-MAPF \citep{yao2024layeredla} and Break Loops \citep{yao2026breakloops}.
LA-MAPF's model forbids following and needs a goal heading, which makes its task harder by an amount that we did not
measure. To test whether the loop's feedback matters, we also ran \emph{independent sampling} in S2 PIBT and H LaCAM
\citep{gideoni2026simple}, whose requests show only the system prompt, the start program and an instruction to
improve it.

\paragraph{Known-Solvable Instances and Statistics.}
Many dense large-agent instances may have no solution, and no complete planner scales to them. We therefore call an instance \emph{known-solvable} if some planner or program of the main study (Claude's runs, the variants and the baselines) solves it within 120\,s, or if tuned \texttt{pp\_pibt}, PP or the LaCAM port solves it within 600\,s. We report success rates over known-solvable instances, which are 58--89\% of the target-density instances. GPT-6.2 Sol's programs solve a few further instances, which we leave out so that all results share one denominator. Differences use unrounded rates. This denominator is the same for every planner, so it keeps the rankings and paired tests among the main study's planners unchanged, but it makes success rates and margins larger than over all instances
(Table~\ref{tab:main} gives both). We give 95\% bootstrap intervals over instances (2,000 resamples), which do not cover
the variation between runs, and report each run separately (Table~\ref{tab:cells}). We compared planners on the same
instances with exact McNemar tests. Our primary comparisons are the 13 outputs against tuned \texttt{pp\_pibt} at the
target density, and the others are exploratory and not corrected for multiple comparisons. Solution cost is SoC/LB,
where the lower bound (LB) sums the agents' shortest path lengths in their own pose graphs, over the instances that both
compared planners solve. Runtime is the penalized average CPU time (PAR) over known-solvable instances, with unsolved
instances counted at 120\,s.

\section{Results}
\label{sec:results}

This section compares \tool's outputs with the baselines, then reports the second LLM, what \tool{} needs, and what
the evolved programs do. Appendix~\ref{app:tables} gives the values behind every figure.

\begin{figure*}[t]
\centering
\includegraphics[width=\textwidth]{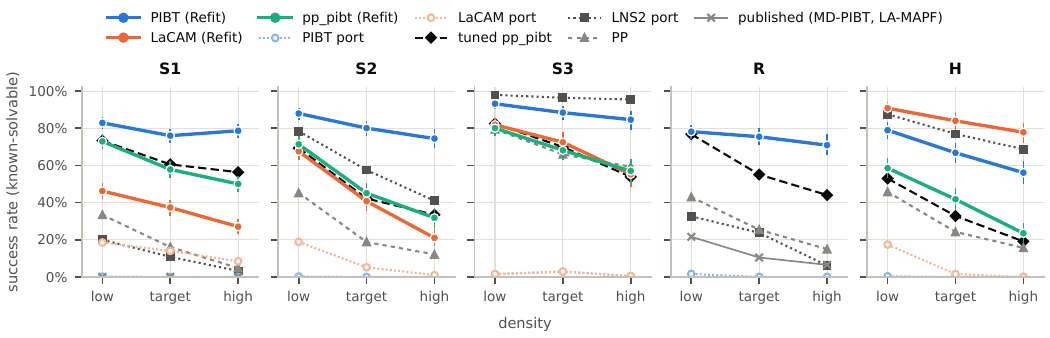}
\caption{Success rate over known-solvable instances at the three test densities, by setting. Colors give \tool's
outputs, with 95\% bootstrap intervals over instances, and light dotted lines give the ports of PIBT and LaCAM where
the algorithm was adapted. The reference planners are tuned \texttt{pp\_pibt} (black), the LNS2 port and PP (gray) and
the published methods (crosses: MD-PIBT in R, and in S1 the best LA-MAPF solver, which solves none and lies under the
PIBT port). \tool's output is the pick among three runs on validation instances, and R has PIBT only.
Tables~\ref{tab:main} and~\ref{tab:density} give the values.}
\label{fig:main}
\end{figure*}

\paragraph{Main Results.}
Figure~\ref{fig:main} shows the success rates. First, the adapted PIBT and LaCAM solve far more instances than their ports. At the target density, the PIBT port solves at most 3\% in every setting and the LaCAM port 2--14\% in the four
settings where LaCAM was adapted, whereas the adapted PIBT solves 67--88\% and the adapted LaCAM 37--84\%. Second, the
adapted PIBT beats tuned \texttt{pp\_pibt} in all five settings, by 15 (S1) to 38 (S2) percentage points (henceforth
points), with $p<0.001$ in every setting, including the held-out setting H. Third, the adapted LaCAM is the best
planner in H (84\%), is not significantly different from tuned \texttt{pp\_pibt} in S2 and S3, and solves 37\% against its 61\% in S1. Fourth, the outputs of the \texttt{pp\_pibt} slot stay within a few points of tuned \texttt{pp\_pibt} in
S1--S3 and gain 9 points in H. Fifth, the published methods solve few instances. MD-PIBT solves 10\% in R, also when tuned. The LA-MAPF solvers run out of memory in S1 and solve at most 2 of 32 sampled instances per density in S2, S3 and H, and inside the two decompositions at most 1 of 36 S1 instances per density, against about half for tuned \texttt{pp\_pibt} (Table~\ref{tab:lamapf}, Appendix~\ref{app:checks}).

\begin{figure}[t]
\centering
\includegraphics[width=\columnwidth]{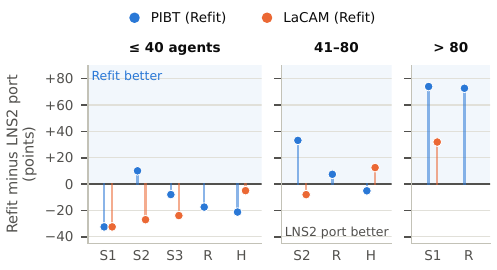}
\caption{\tool's PIBT and LaCAM outputs minus the LNS2 port, a different algorithm that we adapted by hand
(percentage points of success rate over known-solvable instances at the target density), by fleet size. Above zero
\tool's output solves more, below it the port does. Fleet size varies with map type and density, so the panels show
an association, not an effect of fleet size alone. Table~\ref{tab:fleet} gives the success rates and instance
counts.}
\label{fig:fleet}
\end{figure}

\paragraph{Against the LNS2 Port.}
The LNS2 port, another algorithm, places the adapted planners against the strongest planner that we adapted by hand. The LNS2 port is the best planner in S3 (96\% against
88\% for the adapted PIBT, $p<0.001$) and beats the adapted PIBT in H (77\% against 67\%, $p=0.003$), where the
adapted LaCAM beats it (84\%, $p=0.015$). In S1, S2 and R, the adapted PIBT beats it by 22 to 65 points, so the better
of \tool's PIBT and LaCAM outputs leads in four settings. The split follows fleet size (Figure~\ref{fig:fleet}). On
instances with at most 40 agents, the LNS2 port solves 64--96\% and beats \tool's outputs in every setting but S2. On
instances with more than 80 agents, it solves almost none (all its failures are timeouts), whereas the adapted PIBT
solves more than three quarters. On the instances that both solve, the adapted PIBT's plans cost 12--37\% more than the port's in S1, S2 and R, about the same in S3, and about 2.6 times as much in H.

\paragraph{Cost, Runtime and Generalization.}
The adapted PIBT's plans cost within 6\% of tuned \texttt{pp\_pibt}'s in S1--S3, and 43\% and 71\% more in R and H.
Its penalized runtime at the target density is about half of tuned \texttt{pp\_pibt}'s or less (15--42\,s against
45--86\,s), largely because it fails less often. A pair's three runs made 120--172 Claude requests (\$13--42 of
API-equivalent cost) and took 3--30 hours of wall time (Table~\ref{tab:cells}), not counting the writing of the hosts and the tuning of the baselines. On the held-out task structure, the
PIBT gain over tuned \texttt{pp\_pibt} is about as large as on the trained structures or larger (+20 to +39 points). On held-out map types it is smaller in every setting, most in R (+1 against +17 points, where both planners solve every known-solvable instance on one held-out map type) and H (+12 against +41; Figure~\ref{fig:heldout} in the appendix). In H,
the agent model that \tool{} was not developed on, the LaCAM gain (+51 points) is the largest of any pair.

\paragraph{A Second LLM.}
With GPT-6.2 Sol in place of Claude and everything else unchanged, \tool{} again adapts the algorithms. Averaged over
the 13 pairs, a single run solves 48\% of the known-solvable instances at the target density, against 53\% for a single
Claude run. With the pick among three runs, as for
Claude, the outputs solve 54\% against 64\% (Table~\ref{tab:second-family}). GPT-6.2 Sol's outputs are ahead in three
pairs (PIBT in H, LaCAM in S1 and S3), Claude's in six, and the two are within 3 points in the four
\texttt{pp\_pibt} pairs. GPT-6.2 Sol's best output per setting is within 7 points of Claude's in S1, S3 and H and lower
in S2 (44\% against 80\%) and R (60\% against 75\%), and with either LLM it matches or beats tuned \texttt{pp\_pibt}
in every setting. The two LLMs do well in different pairs (the Spearman rank correlation of the 13 pairs' mean single-run success  rates is about 0.3).

\paragraph{Ablations and Sampling.}
In the ablations (Figure~\ref{fig:ablations} in the appendix), without the toolbox, the same loop and parameters solve few instances
(15\% in S1 and 3\% in S2, 61 and 77 points below v1), and the programs fall back to local rules, such as look-ahead
corridors, leader tokens and short escape paths. Tuning the port's parameters without changing its code solves no target-density instance, and two choices of training instances or start programs change the output by at most 9 points (Table~\ref{tab:ablations}). Independent sampling with a similar budget fails in both pairs where we ran it, with 5\% in
S2 and 9\% in H, 75 points below v1. Of its 256 programs, only 8 call the low-level planner, and all 8 score near zero
on the training instances. In these two pairs, the complete loop finds programs that independent sampling does not,
unlike on the benchmarks of \citet{gideoni2026simple}, but we did not isolate which part of the feedback matters.

\paragraph{The Weaker Pairs.}
In half of the \texttt{pp\_pibt} runs (6 of 12 with each LLM), the chosen program is the start program or an equivalent rewrite, which suggests that the slot's scope is too
limited. The LaCAM failure in S1 is not one bad run (its three runs solve 36--39\%), and it comes from the evolved
LaCAM programs, not from LaCAM's search. As the LaCAM host's generator, the three chosen PIBT programs average 77\% in S1
(Appendix~\ref{app:further}), and GPT-6.2 Sol's LaCAM runs average 62\% there.

\paragraph{Reliability and Test Noise.}
Runs of the same pair can differ widely. For example, the three PIBT runs solve 29--76\% in S1 and 27--80\% in S2,
and in the PIBT pairs each additional run adds 5--18 points to the expected success rate of the pick (Figure~\ref{fig:reliability} in the appendix). The
pick selects the run that is best on the test in 14 of the 21 sets of three runs (the 13 pairs, the ablations and the sampling baseline), and a wrong pick costs at most about 4
points. Our results thus describe the procedure of three runs and a pick, not a single run. Retesting seven programs
changed the outcome of the evolved programs on 1 of 2,160 instances and that of tuned \texttt{pp\_pibt}, whose runs
often end near the 120\,s time limit, on about a tenth, so a lighter load on the servers may cut \tool's margins over it by a few points.

\subsection{Algorithmic Insights}
\label{sec:insights}

We annotated each of the 78 programs that the runs chose, 39 per LLM, against a fixed checklist of ideas, with the help of an LLM (Claude Opus~5.5) and checked by keyword searches (Tables~\ref{tab:insights} and~\ref{tab:outputs} in the appendix). Five insights stand out.

First, both LLMs build most programs around the same core. All 54 PIBT and LaCAM programs build a reservation table and call the toolbox's low-level planner, 53 plan whole trips with hard reservations, and 49 make planned agents prefer their next planned pose. The slot was meant to choose each agent's next move, but the programs run a small prioritized planner online. They plan collision-free paths of whole trips for as many agents as
possible, one agent at a time, execute them with PIBT's step, and replan when the plan breaks. This is the design of \texttt{pp\_pibt}, which we had written from an earlier run, and
it resembles local guidance \citep{arita2026localguidance}, which also steers PIBT with planned paths. Unlike local
guidance, no program plans short windows with soft collision penalties. The toolbox offers whole-trip searches with
hard reservations, so the primitives that \tool{} provides shape the design.

Second, the programs recover from planning failures by reordering and repairing. In 49 of the 54 programs, an agent that could not be planned is planned earlier in the next attempt, and 35 keep the plans that still hold and replan only some agents, as LNS does. The two best programs (S3 PIBT and H LaCAM) replan an agent that could not be planned together with the agents parked on its route, starting on it, or
blocking it in time, like the target-based neighborhoods of MAPF-LNS2
(Listing~\ref{lst:neighbourhood} in the appendix).

Third, agents without a plan are treated as obstacles. In 41 of the 54 programs, their current cells are reserved for some steps, so that planned agents route around them.

Fourth, the programs use the agents' sizes in their decisions. In 44 of the 54 programs, larger bodies come earlier in the planning order, as in our prioritized planners (PP and \texttt{pp\_pibt}), whereas the published planners for large agents that we read use sizes in collision checks and feasibility but have no explicit size term in their priority orders. Size also decides, in PIBT's step, which blocker is pushed first. Most of GPT-6.2 Sol's programs push the largest blocker first (20 of 27), whereas three programs make pushing a larger agent costlier. We did not
test whether either rule helps.

Fifth, in LaCAM, most programs (18 of 24) store the plan by joint configuration, so that it survives LaCAM's backtracking and can be followed wherever LaCAM reaches a planned configuration. On top of this core, GPT-6.2 Sol's programs add other searches, such as priority-based search \citep{ma2019pbs} and local repair of colliding paths. As in Late Autumn, the loop arrives at known mechanisms, namely
prioritized planning, PIBT's pushing and LNS-style repair, here combined for agents with bodies of different sizes.

\section{Discussion and Limitations}
\label{sec:discussion}

The results support our claim that \tool{} adapts existing algorithms to new agent models automatically, at the level of the strongest planners available for these agents in success rate. The adapted planners are prioritized planners with repair built on the hosts' generic primitives rather than PIBT or LaCAM in a new form, and the LLM found how to combine the primitives for each agent model. Three observations suggest that its planners do not saturate the problem. First, the LNS2 port still solves more small-fleet instances and returns cheaper plans. Second, results rise with the number of runs. Each additional run raises the expected success rate of the pick by 5--18 points in the PIBT pairs,
and a run stops after at most 20 generations. Third, the two LLMs do well in different pairs, so a search that uses
both could do better than either. \tool{} trades the best possible planner for a small, fixed budget, and a search with
more time, computation and tokens may well go further.

\paragraph{Limitations.}
We used two LLMs, three runs per pair and 32$\times$32 maps. On 64$\times$64 maps, the best output trails the
strongest reference planner significantly in 1 of 10 cases (Appendix~\ref{app:checks}), and training on such maps
might improve it. Many target-density instances are solved by no planner even
with 600\,s (11--43\% by setting), and whether they have solutions is unknown. The evolved programs have no completeness guarantee. The decompositions and the sampling baseline ran on a sample and on two pairs. Where we name the better of \tool's PIBT and LaCAM outputs in a setting, we chose between the two by their test results rather than on validation instances. Our intervals reflect the sampling of test instances, not the variation between runs.

\section{Conclusions}

We asked whether the adaptation of MAPF algorithms to new agent models can be automated. \tool{} did so for three algorithms and five agent models, one of them held out, with LLMs from two model families, at tens of dollars
of LLM use per adaptation. In success rate, its best planners match or outperform the strongest planners available for these agents, except a tuned hand adaptation of MAPF-LNS2 on small fleets. The loop combined known ideas, prioritized planning with
repair, for agents with bodies of different sizes. It would be interesting to give the loop larger budgets and other primitives, e.g., soft reservations or windowed searches, and to extend it to more algorithms and to lifelong MAPF.

\bibliography{references}

\clearpage
\appendix
\begin{center}{\Large\bfseries Appendix}\end{center}

\section{Further Figures and Tables}
\label{app:further}

This section holds the figures and tables that the main text refers to but that did not fit in it. For disk-shaped agents on graphs, MAPF is NP-hard \citep{agafonov2025intractable} and PSPACE-complete \citep{zhang2026pspace}; whether these results carry over to rectangles on grids is open.

\paragraph{The Swap Test.} The LaCAM failure in S1 is not one bad run, since its three runs solve 36--39\%, although LaCAM with PIBT's
step as its generator solves in principle every instance that PIBT solves. To separate LaCAM's search from the evolved
programs, we ran each chosen PIBT program as the LaCAM host's generator and each LaCAM program as the PIBT host's step.
With the same program, the LaCAM host solves more than the PIBT host in S1 (77\% against 52\%), S2 (68\% against
54\%) and H (65\% against 48\%), and as many in S3. The gap thus comes from the evolved LaCAM programs, and
GPT-6.2 Sol's LaCAM programs, which solve 62\% in S1, agree with this conclusion.

\begin{table}[h!]
\centering
\scriptsize
\setlength{\tabcolsep}{3pt}
\begin{tabular}{>{\raggedright\arraybackslash}p{2.3cm}>{\raggedright\arraybackslash}p{2.9cm}>{\raggedright\arraybackslash}p{2.5cm}}
\toprule
Work & Agent model & Algorithm adapted \\
\midrule
\citet{li2019largeagents} & multi-cell agents & CBS \\
G-MAPF \citep{atzmon2020gmapf} & heterogeneous agents & CBS \\
\citet{veerapaneni2026cbsprotocol} & heterogeneous agents, each with its own planner & CBS, as a coordination protocol \\
Layered LA-MAPF \citep{yao2024layeredla} & rotating block agents & CBS and LaCAM, inside the decomposition that LayeredMAPF \citep{yao2024layeredmapf} introduced for point agents \\
Break Loops \citep{yao2026breakloops} & large agents & a further decomposition \\
MD-PIBT \citep{jiang2026mdpibt} & square multi-cell agents & PIBT, over agent dependencies \\
HetPIBT \citep{chakravarty2026hetpibt} & fleets of mixed sizes & PIBT \\
\citet{zhang2023mapft} & single-cell agents with turn actions & CBS \\
EPIBT \citep{yukhnevich2026epibt} & single-cell agents with rotations & PIBT \\
MAPF-POST \citep{hoenig2016mapfpost} & single-cell agents with kinematic constraints & post-processing of MAPF plans \\
\citet{nagai2026mawpf} & AGVs, one motion model & PP, LNS2, PIBT and LaCAM \\
\citet{yakovlev2019differential} & differential-drive robots of unequal sizes & PP \\
CCBS, CL-CBS, db-LaCAM \citep{andreychuk2019ccbs,wen2022clmapf,moldagalieva2026dblacam} & shaped or car-like agents in continuous space, at smaller scale & CBS and LaCAM \\
\bottomrule
\end{tabular}
\caption{MAPF methods designed by hand for agents with bodies or turns.}
\label{tab:largeagents}
\end{table}

\begin{figure}[tp]
\centering
\includegraphics[width=\columnwidth]{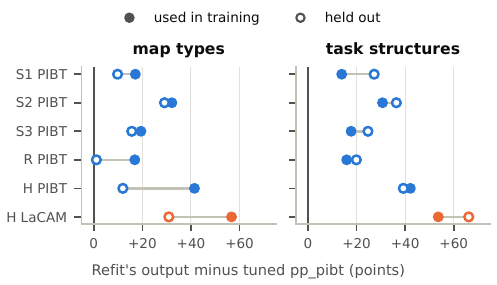}
\caption{Gain of \tool's output over tuned \texttt{pp\_pibt} (points), all densities pooled, on map types (left) and
task structures (right) used in training (filled) or held out (hollow). The held-out map types are warehouse-tight and
scatter in S1 and R, and rooms and scatter in S2, S3 and H. The held-out structure is stations, and task structures are
compared on training map types only. Tuned \texttt{pp\_pibt} is the common reference planner of all algorithms
(Section~\ref{sec:setup}). Table~\ref{tab:heldout} gives the values and instance counts.}
\label{fig:heldout}
\end{figure}

\begin{figure}[tp]
\centering
\includegraphics[width=\columnwidth]{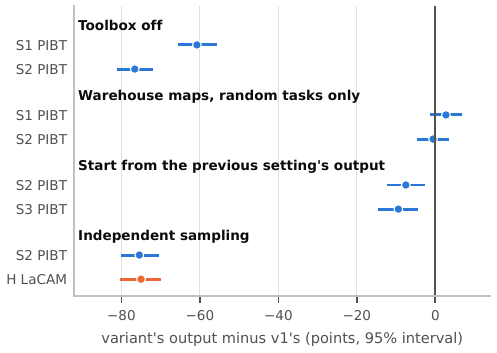}
\caption{Each variant's output minus v1's on the same known-solvable instances at the target density (points), with
paired 95\% intervals, for PIBT pairs (blue) and LaCAM pairs (orange). Table~\ref{tab:ablations} gives the values and
the means over runs.}
\label{fig:ablations}
\end{figure}

\begin{figure}[tp]
\centering
\includegraphics[width=\columnwidth]{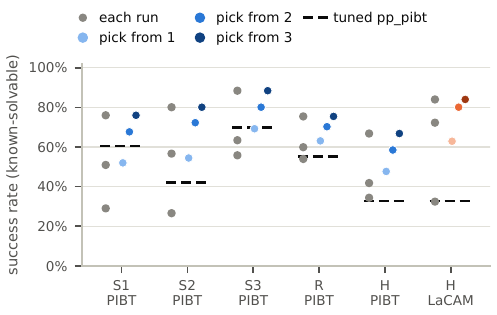}
\caption{PIBT in all five settings and H LaCAM at the target density. Gray marks give the success rate of each run's
program. Blue marks (orange for LaCAM) give the expected success rate of the pick on common validation from $k$ of the
three runs, averaged over the subsets of size $k$ (darker for larger $k$). The dashed line is tuned \texttt{pp\_pibt}. Some marks lie on the dashed line.
Table~\ref{tab:cells} gives the values, all 13 pairs and the runs' costs.}
\label{fig:reliability}
\end{figure}

\begin{listing}[tp]
\begin{lstlisting}[language=Python,basicstyle={\scriptsize\ttfamily}]
def neighbourhood(sol, f, size):
  # host toolbox: everyone else's paths
  table = tb.new_table()
  ...
  rc = route_cells(f)  # cells of f's route
  # agents parked on f's route
  goalers = [i for i in sol if i != f
             and cells_of(i, sol[i][-1]) & rc]
  # agents that start on f's route
  starters = [i for i in range(n) if i != f
              and cells_of(i, poses[i]) & rc]
  # agents that block f in time
  timing = blockers_for(table, f, 3)
  N = [f]
  for group in (goalers, starters, timing):
    ...  # add agents until N has `size`
  return N
\end{lstlisting}
\caption{The neighborhood rule of the best evolved program (S3, PIBT), an abridged excerpt, lightly renamed and not
runnable on its own. Here \texttt{sol} maps the planned agents to their paths, agent \texttt{f} could not be planned,
\texttt{tb} is the host's toolbox, and \texttt{route\_cells(f)} gives the cells of f's shortest path when alone. The
program replans f together with the agents returned.}
\label{lst:neighbourhood}
\end{listing}

\begin{table}[tp]
\centering
\scriptsize
\setlength{\tabcolsep}{3pt}
\begin{tabular}{@{}>{\raggedright\arraybackslash}p{3.3cm}ccccc@{}}
\toprule
 & \multicolumn{2}{c}{Claude} & \multicolumn{2}{c}{GPT-6.2 Sol} & \\
Idea in the chosen program & PIBT & LaCAM & PIBT & LaCAM & \texttt{pp\_pibt} \\
\midrule
Programs & 15 & 12 & 15 & 12 & 12 \\
Reservation table and low-level planner & 15 & 12 & 15 & 12 & host \\
Whole-trip paths, hard reservations & 15 & 12 & 15 & 11 & host \\
Short windows with soft penalties & 0 & 0 & 0 & 0 & 0 \\
Planned next pose preferred in the step & 15 & 12 & 13 & 9 & host \\
Failed agent planned earlier next time & 15 & 12 & 15 & 7 & -- \\
Partial repair of a subset (LNS-style) & 12 & 6 & 12 & 5 & 10 \\
Cells of agents without a plan reserved & 12 & 10 & 12 & 7 & host \\
Larger bodies earlier in the order & 9 & 12 & 14 & 9 & 11 \\
Largest blocker pushed first & 0 & 0 & 11 & 9 & -- \\
Larger blockers costlier to push & 0 & 1 & 0 & 2 & -- \\
Penalties on revisited poses (livelock) & 11 & 4 & -- & 7 & -- \\
Plan stored by joint configuration & -- & 8 & -- & 10 & -- \\
Median length (lines) & 319 & 265 & 782 & 494 & -- \\
\bottomrule
\end{tabular}
\caption{Ideas in the programs that the runs chose, by LLM and algorithm (counts of programs). For \texttt{pp\_pibt},
the counts cover the 12 runs whose chosen program is not the start program (6 per LLM), and ``host'' marks ideas that
the host already implements. A dash means not counted. Each program was annotated against a fixed checklist with the
help of an LLM; the counts of reservation tables, searches, sizes and lengths were checked by keyword searches. The annotations are released with the code.}
\label{tab:insights}
\end{table}

\begin{table*}[tp]
\centering
\scriptsize
\setlength{\tabcolsep}{4pt}
\begin{tabular}{l l c c c p{11.6cm}}
\toprule
Pair & LLM & Run & Success (\%) & Lines & Ideas \\
\midrule
S1 PIBT & Claude & 3 & 76 & 285 & PP, agents that failed before go first, randomized restarts; partial repair; full replan on stalls; revisit penalty \\
 & GPT & 3 & 50 & 782 & PP every few steps, hemmed-in goals first, larger bodies next; on stalls a focus agent passes, others shelter \\
\addlinespace[2pt]
S2 PIBT & Claude & 2 & 80 & 368 & PP ordered by goal and body overlaps with routes; restarts promote failed agents; partial repair; avoid planned cells \\
 & GPT & 1 & 35 & 842 & PP every few steps, larger first; repair evicts blocking routes; pairwise let-pass maneuvers; parking escapes on stalls \\
\addlinespace[2pt]
S3 PIBT & Claude & 2 & 88 & 505 & PP in dependency order, larger first on ties; failed agents moved before blockers; LNS on failures, then delays \\
 & GPT & 2 & 49 & 711 & PP over several orders (failed first, larger first, goals on others' routes last); blockers moved aside; revisit penalty \\
\addlinespace[2pt]
R PIBT & Claude & 3 & 75 & 285 & PP, larger bodies first, restarts with failed agents first; partial repair; stalls trigger random swaps of growing strength \\
 & GPT & 1 & 60 & 909 & PP by goal dependencies or deepest goals first, larger first; stalls: a lead passes, others take refuges \\
\addlinespace[2pt]
H PIBT & Claude & 1 & 67 & 354 & PP by decaying failure counts; failed agents held, move only to plan-safe poses; reactive PIBT when replans thrash \\
 & GPT & 2 & 77 & 766 & goal headings chosen jointly by backtracking; one-at-a-time planning; threatened agents use sidings; two-step yields \\
\midrule
S1 LaCAM & Claude & 1 & 37 & 263 & PP at the root (larger-first or nearer-first orders), failed agents first on restart; replan when many agents drift \\
 & GPT & 1 & 75 & 736 & whole-trip PP when few agents are unfinished, PP for jammed groups; head-on jams: one agent takes a refuge, the other passes \\
\addlinespace[2pt]
S2 LaCAM & Claude & 1 & 41 & 333 & PP per new configuration, past failures and larger first; partial plans fixed for a safe window, then repaired \\
 & GPT & 3 & 7 & 504 & PP in several orders (larger first, goal dependencies, random), then LNS rounds; plans guide PIBT; revisit costs \\
\addlinespace[2pt]
S3 LaCAM & Claude & 2 & 72 & 223 & PP at every configuration off plan; order from start and goal overlaps of solo paths, ties larger first \\
 & GPT & 1 & 82 & 897 & goal headings pruned; min-conflicts search over full paths (weights, tabu); PP fallback; agents in conflict stopped \\
\addlinespace[2pt]
H LaCAM & Claude & 2 & 84 & 465 & PP, agents at goal last, larger first; plans stored per configuration; LNS repair grown along conflicts; revisit penalty \\
 & GPT & 1 & 54 & 301 & PP, larger then farther first, failed first on restart; plans stored per configuration; partial prefixes; repeat-move penalty \\
\midrule
S1 \texttt{pp\_pibt} & Claude & 3 & 58 & 8 & the slot's default, rewritten with the same behavior \\
 & GPT & 2 & 60 & 7 & the slot's default, unchanged \\
\addlinespace[2pt]
S2 \texttt{pp\_pibt} & Claude & 2 & 45 & 9 & the slot's default, unchanged \\
 & GPT & 1 & 44 & 7 & the slot's default, unchanged \\
\addlinespace[2pt]
S3 \texttt{pp\_pibt} & Claude & 3 & 68 & 402 & orders scored by trial PP (larger, stuck or random first; failed first on restart); LNS-style repair of blockers \\
 & GPT & 1 & 68 & 6 & the slot's default, rewritten with the same behavior \\
\addlinespace[2pt]
H \texttt{pp\_pibt} & Claude & 1 & 42 & 81 & the slot's default, plus full replans with longest-stuck agents first on stalls; partial replans late in the run \\
 & GPT & 3 & 39 & 230 & rotating focus agent and its two main blockers; two orders compared by trial PP; small partial replans \\
\bottomrule
\end{tabular}
\caption{The 26 output programs: for each of the 13 setting-algorithm pairs and each designer LLM (Claude Opus 5.5 and GPT-6.2 Sol), the program that \tool{} picked on validation instances among its three runs. Pair: setting and host algorithm. Run: the run (1 to 3) that produced the program. Success: success rate (\%) at the target density over the known-solvable test instances. Lines: length of the program file (Claude's files carry a two-line header). Ideas: the program's distinctive decisions. PP is prioritized planning of whole-trip space-time paths, one agent at a time, against hard reservations of the agents planned before; LNS (large neighborhood search) replans a few agents around the others' paths. In the PIBT and LaCAM rows, the programs execute the planned moves, or try them first, in a pushing step that they write themselves on the host's step interface. In the \texttt{pp\_pibt} rows, the host plans by PP and moves the agents by PIBT's step, and the slot decides when to replan, which agents and in what order; trial PP means that the slot runs PP itself to compare orders. The slot's default replans every agent at the start, when a planned agent is off its plan, and periodically while some agents have no plan, keeping the current order. We obtained the ideas by reading each program against a fixed checklist (planning, collisions, replanning triggers, agent order, use of body size, turns, deadlock handling, toolbox calls, budgets, new ideas) with the help of an LLM, and checked each idea in the program text.}
\label{tab:outputs}
\end{table*}

\section{Full Results}
\label{app:tables}

This appendix gives the retest behind the test-noise estimate and the values behind the figures of
Section~\ref{sec:results}.

\paragraph{Test Noise.} We retested seven programs on the same instances. The evolved PIBT and LaCAM programs gave the
same outcome on all but one of 2,160 instances. The exception, an H LaCAM instance, timed out at 120\,s in the test and
was solved in 91\,s in the retest. Their outcomes are stable even though many of their failures are timeouts. Tuned
\texttt{pp\_pibt}, whose runs often end near the 120\,s time limit, changed on about a tenth of the instances and solved about 4 points
more on a less loaded server.

\begin{table*}[tp]
\centering
{\small \setlength{\tabcolsep}{4pt}
\begin{tabular}{l l r r r r r r r r}
\toprule
 & & \multicolumn{3}{c}{\tool's output} & \multicolumn{5}{c}{Baselines} \\
\cmidrule(lr){3-5}\cmidrule(lr){6-10}
Setting & Instances & PIBT & LaCAM & \texttt{pp\_pibt} & Tuned \texttt{pp\_pibt} & LNS2 port & PP & LaCAM port & Published \\
\midrule
S1 & 479 known-solvable & \textbf{76} {\scriptsize[72,80]} & 37 {\scriptsize[33,42]} & 58 {\scriptsize[53,62]} & 61 & 11 & 16 & 14 & 0$^b$ \\
 & {\scriptsize all 540} & {\scriptsize 67} & {\scriptsize 33} & {\scriptsize 51} & {\scriptsize 54} & {\scriptsize 10} & {\scriptsize 14} & {\scriptsize 12} & {\scriptsize 0} \\
\addlinespace
S2 & 346 known-solvable & \textbf{80} {\scriptsize[76,84]} & 41 {\scriptsize[36,46]} & 45 {\scriptsize[40,50]} & 42 & 58 & 19 & 5 & -- \\
 & {\scriptsize all 480} & {\scriptsize 58} & {\scriptsize 29} & {\scriptsize 33} & {\scriptsize 30} & {\scriptsize 41} & {\scriptsize 14} & {\scriptsize 4} & -- \\
\addlinespace
S3 & 276 known-solvable & 88 {\scriptsize[84,92]} & 72 {\scriptsize[67,78]} & 68 {\scriptsize[63,73]} & 70 & \textbf{96} & 66 & 3 & -- \\
 & {\scriptsize all 480} & {\scriptsize 51} & {\scriptsize 42} & {\scriptsize 39} & {\scriptsize 40} & {\scriptsize 55} & {\scriptsize 38} & {\scriptsize 2} & -- \\
\addlinespace
R & 354 known-solvable & \textbf{75} {\scriptsize[71,80]} & -- & -- & 55 & 24 & 25 & 35 & 10$^a$ \\
 & {\scriptsize all 540} & {\scriptsize 49} & -- & -- & {\scriptsize 36} & {\scriptsize 16} & {\scriptsize 17} & {\scriptsize 23} & {\scriptsize 7} \\
\addlinespace
H & 256 known-solvable & 67 {\scriptsize[61,72]} & \textbf{84} {\scriptsize[79,88]} & 42 {\scriptsize[36,48]} & 33 & 77 & 24 & 2 & -- \\
 & {\scriptsize all 360} & {\scriptsize 48} & {\scriptsize 60} & {\scriptsize 30} & {\scriptsize 23} & {\scriptsize 55} & {\scriptsize 17} & {\scriptsize 1} & -- \\
\bottomrule
\end{tabular}
\par}
\caption{Success rate (\%) at the target density, over the known-solvable instances (first row of each setting, with
95\% bootstrap intervals over instances for \tool's outputs) and over all generated instances (second row). \tool's output is the pick among three runs on validation instances. The best value per setting is in bold. R has PIBT
only, and the PIBT port solves 0--3\% everywhere. The LNS2 port is our large-agent port, tuned per setting.
$^a$MD-PIBT. $^b$The best of LA-CBS, LA-CBSH2-RTC and LA-LaCAM, which solve none of the 1,620 S1 instances. Each fails
on 1,131--1,617 of them, almost all at the 3\,GB memory cap according to the run logs, and times out on the rest.}
\label{tab:main}
\bigskip
{\small
\begin{tabular}{l l r r r r r r r}
\toprule
 & & & \multicolumn{3}{c}{\tool's output} & \multicolumn{3}{c}{Baselines} \\
\cmidrule(lr){4-6}\cmidrule(lr){7-9}
Setting & Density & Known-solvable & PIBT & LaCAM & \texttt{pp\_pibt} & Tuned \texttt{pp\_pibt} & LNS2 port & PP \\
\midrule
S1 & Low & 491/540 & 83 & 46 & 73 & 73 & 20 & 33 \\
 & Target & 479/540 & 76 & 37 & 58 & 61 & 11 & 16 \\
 & High & 440/540 & 79 & 27 & 50 & 56 & 3 & 5 \\
\addlinespace
S2 & Low & 398/480 & 88 & 68 & 71 & 69 & 78 & 45 \\
 & Target & 346/480 & 80 & 41 & 45 & 42 & 58 & 19 \\
 & High & 305/480 & 74 & 21 & 32 & 33 & 41 & 12 \\
\addlinespace
S3 & Low & 336/480 & 93 & 82 & 80 & 82 & 98 & 79 \\
 & Target & 276/480 & 88 & 72 & 68 & 70 & 96 & 66 \\
 & High & 221/480 & 85 & 55 & 57 & 54 & 95 & 59 \\
\addlinespace
R & Low & 435/540 & 78 & -- & -- & 77 & 33 & 43 \\
 & Target & 354/540 & 75 & -- & -- & 55 & 24 & 25 \\
 & High & 261/540 & 71 & -- & -- & 44 & 6 & 15 \\
\addlinespace
H & Low & 304/360 & 79 & 91 & 59 & 53 & 88 & 46 \\
 & Target & 256/360 & 67 & 84 & 42 & 33 & 77 & 24 \\
 & High & 230/360 & 56 & 78 & 23 & 19 & 69 & 16 \\
\bottomrule
\end{tabular}
\par}
\caption{Success rate (\%) over known-solvable instances at each test density (Figure~\ref{fig:main}), of \tool's outputs and of the baselines the figure shows, with the number of known-solvable instances.}
\label{tab:density}
\end{table*}

\begin{table*}[tp]
\centering
{\small
\begin{tabular}{l l r r r r r}
\toprule
Setting & Agents & Known-solvable & \tool: PIBT & \tool: LaCAM & Tuned \texttt{pp\_pibt} & LNS2 port \\
\midrule
S1 & $\le$40 & 40 & 55 & 55 & 50 & \textbf{88} \\
S1 & $>$80 & 439 & \textbf{78} & 36 & 62 & 4 \\
\addlinespace
S2 & $\le$40 & 159 & \textbf{74} & 36 & 42 & 64 \\
S2 & 41--80 & 187 & \textbf{86} & 44 & 42 & 52 \\
\addlinespace
S3 & $\le$40 & 276 & 88 & 72 & 70 & \textbf{96} \\
\addlinespace
R & $\le$40 & 63 & 73 & -- & 79 & \textbf{90} \\
R & 41--80 & 27 & \textbf{74} & -- & 70 & 67 \\
R & $>$80 & 264 & \textbf{76} & -- & 48 & 3 \\
\addlinespace
H & $\le$40 & 80 & 60 & 76 & 49 & \textbf{81} \\
H & 41--80 & 176 & 70 & \textbf{88} & 26 & 75 \\
\bottomrule
\end{tabular}
\par}
\caption{Success rate (\%) over the known-solvable instances at the target density by fleet size
(Figure~\ref{fig:fleet}), with the number of known-solvable instances. The best value per row is in bold.}
\label{tab:fleet}
\bigskip
{\small
\begin{tabular}{l r r r r}
\toprule
 & \multicolumn{2}{c}{Map types} & \multicolumn{2}{c}{Task structures$^c$} \\
\cmidrule(lr){2-3}\cmidrule(lr){4-5}
Pair & Training & Held out & Training & Held out \\
\midrule
S1 PIBT & +17 {\scriptsize(1,104)} & +10 {\scriptsize(306)} & +14 {\scriptsize(836)} & +27 {\scriptsize(268)} \\
S2 PIBT & +32 {\scriptsize(812)} & +29 {\scriptsize(237)} & +31 {\scriptsize(603)} & +36 {\scriptsize(209)} \\
S3 PIBT & +19 {\scriptsize(654)} & +16 {\scriptsize(179)} & +18 {\scriptsize(496)} & +25 {\scriptsize(158)} \\
R PIBT & +17 {\scriptsize(864)} & +1 {\scriptsize(186)} & +16 {\scriptsize(653)} & +20 {\scriptsize(211)} \\
H PIBT & +41 {\scriptsize(531)} & +12 {\scriptsize(259)} & +42 {\scriptsize(401)} & +39 {\scriptsize(130)} \\
H LaCAM & +57 {\scriptsize(531)} & +31 {\scriptsize(259)} & +54 {\scriptsize(401)} & +66 {\scriptsize(130)} \\
\bottomrule
\end{tabular}
\par}
\caption{\tool's output minus tuned \texttt{pp\_pibt} (percentage points), all densities pooled, on map types and
task structures used or not used in training (Figure~\ref{fig:heldout}). The number of known-solvable instances is in
brackets. $^c$On training map types only.}
\label{tab:heldout}
\bigskip
{\small
\begin{tabular}{l r r r r r r}
\toprule
 & \multicolumn{2}{c}{Layered LA-MAPF} & \multicolumn{2}{c}{Break Loops} & & \\
\cmidrule(lr){2-3}\cmidrule(lr){4-5}
Density & CBS & LaCAM & CBS & LaCAM & Tuned \texttt{pp\_pibt} & \tool: PIBT \\
\midrule
Low & 0 & 1 & 0 & 1 & 22 & 27 \\
Target & 0 & 0 & 0 & 1 & 18 & 23 \\
High & 0 & 0 & 0 & 0 & 19 & 22 \\
\bottomrule
\end{tabular}
\par}
\caption{LA-MAPF inside two decompositions (Layered LA-MAPF and Break Loops, each with CBS or LaCAM on every level) on
108 S1 test instances, 36 per density. The table gives the instances solved within 120\,s and 3\,GB, and those solved
by tuned \texttt{pp\_pibt} and \tool's PIBT output on the same instances. The median size of the largest level, among
the runs that report it, ranges from 48 to 110.5 agents.}
\label{tab:lamapf}
\end{table*}

\begin{table*}[t]
\centering
{\small
\begin{tabular}{l l r r r r r}
\toprule
Variant & Pair & v1 & Variant & Variant $-$ v1 (points) & Runs' mean, v1 & Runs' mean, variant \\
\midrule
Toolbox off & S1 PIBT & 76 & 15 & $-$61 {\scriptsize[$-$66, $-$56]} & 52 & 14 \\
Toolbox off & S2 PIBT & 80 & 3 & $-$77 {\scriptsize[$-$81, $-$72]} & 54 & 2 \\
Warehouse maps, random tasks only & S1 PIBT & 76 & 79 & +3 {\scriptsize[$-$1, 7]} & 52 & 68 \\
Warehouse maps, random tasks only & S2 PIBT & 80 & 79 & $-$1 {\scriptsize[$-$5, 3]} & 54 & 60 \\
Start from previous setting's output & S2 PIBT & 80 & 73 & $-$8 {\scriptsize[$-$12, $-$3]} & 54 & 55 \\
Start from previous setting's output & S3 PIBT & 88 & 79 & $-$9 {\scriptsize[$-$14, $-$4]} & 69 & 78 \\
Independent sampling & S2 PIBT & 80 & 5 & $-$75 {\scriptsize[$-$80, $-$71]} & 54 & 4 \\
Independent sampling & H LaCAM & 84 & 9 & $-$75 {\scriptsize[$-$80, $-$70]} & 63 & 4 \\
\midrule
Port, parameters tuned only & S1 / S2 PIBT & -- & 0 / 0 & & & \\
\bottomrule
\end{tabular}
\par}
\caption{Variants of v1 at the target density, over each setting's known-solvable instances
(Figure~\ref{fig:ablations}). The table gives each pair's output under v1 and under the variant on the same instances
(success rate, \%) and the difference (variant minus v1, percentage points) with its 95\% paired interval. It also
gives the mean over each version's three runs (\%, descriptive).}
\label{tab:ablations}
\bigskip
{\small
\begin{tabular}{l r c r r r r r r r r}
\toprule
 & & & \multicolumn{3}{c}{Pick from $k$ runs} & \multicolumn{5}{c}{Cost of the three runs} \\
\cmidrule(lr){4-6}\cmidrule(lr){7-11}
Pair & Tuned \texttt{pp\_pibt} & Runs 1 / 2 / 3 & $k=1$ & $k=2$ & $k=3$ & Calls & Output tokens & \$ & LLM h & Wall h \\
\midrule
S1 PIBT & 61 & 29 / 51 / 76 & 52 & 68 & 76 & 132 & 1.0M & 27 & 2.6 & 6.6 \\
S1 LaCAM & 61 & 37 / 39 / 36 & 37 & 37 & 37 & 140 & 0.8M & 25 & 2.1 & 22.4 \\
S1 \texttt{pp\_pibt} & 61 & 58 / 59 / 58 & 58 & 58 & 58 & 120 & 0.4M & 13 & 1.6 & 11.7 \\
\addlinespace
S2 PIBT & 42 & 57 / 80 / 27 & 54 & 72 & 80 & 144 & 1.7M & 42 & 4.5 & 7.6 \\
S2 LaCAM & 42 & 41 / 18 / 9 & 23 & 33 & 41 & 132 & 0.9M & 26 & 2.5 & 25.5 \\
S2 \texttt{pp\_pibt} & 42 & 45 / 45 / 48 & 46 & 45 & 45 & 132 & 0.7M & 18 & 1.8 & 14.1 \\
\addlinespace
S3 PIBT & 70 & 56 / 88 / 63 & 69 & 80 & 88 & 144 & 1.7M & 41 & 4.4 & 3.2 \\
S3 LaCAM & 70 & 72 / 72 / 76 & 73 & 72 & 72 & 120 & 1.1M & 27 & 3.0 & 14.5 \\
S3 \texttt{pp\_pibt} & 70 & 69 / 67 / 68 & 68 & 68 & 68 & 164 & 1.2M & 31 & 3.1 & 17.4 \\
\addlinespace
R PIBT & 55 & 60 / 54 / 75 & 63 & 70 & 75 & 164 & 1.5M & 40 & 3.9 & 9.5 \\
\addlinespace
H PIBT & 33 & 67 / 34 / 42 & 48 & 58 & 67 & 148 & 1.4M & 37 & 3.6 & 5.2 \\
H LaCAM & 33 & 72 / 84 / 32 & 63 & 80 & 84 & 172 & 1.3M & 37 & 3.5 & 29.7 \\
H \texttt{pp\_pibt} & 33 & 42 / 35 / 39 & 39 & 40 & 42 & 160 & 0.6M & 18 & 2.3 & 16.5 \\
\midrule
All 13 pairs & & & & & & 1872 & 14.1M & 382 & 38.9 & 183.8 \\
\bottomrule
\end{tabular}
\par}
\caption{Each of the 13 pairs at the target density (Figure~\ref{fig:reliability}). The table gives the success rate (\%)
over known-solvable instances of tuned \texttt{pp\_pibt} and of each run's program, and the expected success rate of
the pick on common validation from $k$ of the three runs, averaged over the subsets of size $k$. It also gives the cost
of the three training runs, namely Claude calls, output tokens, API-equivalent dollars as reported by the Claude command-line
interface, LLM time and wall time. Calls and dollars cover program generation only, not evaluation or selection.}
\label{tab:cells}
\end{table*}

\section{The Second LLM}
\label{app:second}

Table~\ref{tab:second-family} gives each pair's runs and outputs with Claude Opus~5.5 and GPT-6.2 Sol. With GPT-6.2 Sol, everything else was the same, namely v1's parameters, the seeds, the hosts, the training, validation and test
instances, and the selection rule. A GPT-6.2 Sol run made 40--76 requests (50 on average, against 48 for a Claude run),
with about 11k output tokens per request, and took 1.8--5.9 hours of LLM time. The 39 runs made 1,932 requests. Two
of GPT-6.2 Sol's three H LaCAM runs return plans whose cost (SoC/LB) is 11 and 35 times tuned \texttt{pp\_pibt}'s (the LaCAM port's: 15
times), against at most 1.9 times for Claude's H LaCAM runs. Averaged over runs, LaCAM gives each LLM its best results in S3 and its worst in S2. The Codex interface has no
system-prompt option, so the system prompt is prepended to the user prompt there.

\begin{table*}[tp]
\centering
\small
\begin{tabular}{@{}lcccccc@{}}
\toprule
 & \multicolumn{2}{c}{Claude Opus 5.5} & \multicolumn{2}{c}{GPT-6.2 Sol} & \multicolumn{2}{c}{Cost vs.\ tuned \texttt{pp\_pibt}} \\
\cmidrule(lr){2-3}\cmidrule(lr){4-5}\cmidrule(lr){6-7}
Pair & Runs: mean (range) & Output & Runs: mean (range) & Output & Claude & GPT \\
\midrule
S1 PIBT & 52 (29--76) & 76 & 41 (34--50) & 50 & 1.64 & 2.99 \\
S2 PIBT & 54 (27--80) & 80 & 30 (8--47) & 35 & 1.39 & 3.18 \\
S3 PIBT & 69 (56--88) & 88 & 32 (20--49) & 49 & 1.00 & 1.03 \\
R PIBT & 63 (54--75) & 75 & 60 (59--63) & 60 & 1.50 & 2.28 \\
H PIBT & 48 (34--67) & 67 & 65 (58--77) & 77 & 1.64 & 2.05 \\
\midrule
S1 LaCAM & 37 (36--39) & 37 & 62 (49--75) & 75 & 10.47 & 4.85 \\
S2 LaCAM & 23 (9--41) & 41 & 7 (7--7) & 7 & 1.73 & 3.07 \\
S3 LaCAM & 73 (72--76) & 72 & 81 (79--83) & 82 & 0.99 & 0.98 \\
H LaCAM & 63 (32--84) & 84 & 33 (7--54) & 54 & 1.55 & 15.83 \\
\midrule
S1 \texttt{pp\_pibt} & 58 (58--59) & 58 & 60 (60--60) & 60 & 1.00 & 1.00 \\
S2 \texttt{pp\_pibt} & 46 (45--48) & 45 & 45 (44--46) & 44 & 1.02 & 1.03 \\
S3 \texttt{pp\_pibt} & 68 (67--69) & 68 & 66 (64--68) & 68 & 0.99 & 0.99 \\
H \texttt{pp\_pibt} & 39 (35--42) & 42 & 37 (32--40) & 39 & 1.06 & 1.03 \\
\midrule
Mean & 53 & 64 & 48 & 54 & & \\
\bottomrule
\end{tabular}
\caption{Each LLM at the target density: success rate (\%) on the known-solvable instances of a single run, as the mean of
the three runs and their range, and of the output, i.e., the run picked on common validation; and the plans' cost
(SoC/LB) relative to tuned \texttt{pp\_pibt}'s on the instances both solve, averaged over the three runs. The pick of
GPT-6.2 Sol's runs is a run that is best on the test in 8 of the 13 pairs (counting ties).}
\label{tab:second-family}
\end{table*}

\section{Details of v1}
\label{app:recipe}

\paragraph{Score.} A program's score is the mean over the $n=60$ training instances of $(\mathrm{LB}/\mathrm{SoC})^{\gamma}$, with $\gamma=3$, for
a solved instance, and of $10^{-9}$ times the share of agents at their goals for an unsolved one. The second term only
breaks ties between programs that solve the same instances (LaCAM reports no agents at their goals, so its unsolved
runs score 0). Each training instance is run once, with a 60\,s limit. The exponent sets how much cost counts next to coverage: a plan that costs 50\% more scores 70\% lower with $\gamma=3$, against 33\% lower with $\gamma=1$. We chose 3 so that differences in cost stay visible in the score next to differences in the number of solved instances.

\paragraph{Training Instances.} The 60 training instances are at the per-type target densities, balanced over the
training map types and the three training structures (random, flow and swap). Each generation makes 6 fresh random
instances. The training set is then the newest generation's instances plus a seeded sample of older ones, so it keeps
60 instances, and every program in the population is re-scored on it.

\paragraph{Operators and Parents.} In each generation, the LLM writes $m=4$ programs, two requests at a time. Each request
draws an operator with probabilities $\mathbf{w}$, namely improve 0.5, combine 0.2, explore 0.2 and simplify 0.1. Improve and simplify take the
best of three random programs of the population as the parent (a tournament) and show its two worst training
instances, drawn as maps with their statistics. Combine adds one of the five best other programs, and explore shows the
three best programs. Every request also shows the reasons for the last three rejections.

\paragraph{Acceptance.} A new program must pass a static check and compile. The static check allows only a few common modules (e.g., math, heapq and numpy) and forbids file access, dynamic code and the host's private attributes. It prevents accidents but is not a sandbox: the code runs in the same process as the validator, so a deliberately crafted program could tamper with it. None of the programs in our runs refers to the evaluator, the validator or module internals. A request is a separate conversation, in which the LLM sees what the request shows (and the reasons for recent rejections) but not earlier requests. A program may keep data between its calls while the planner solves one instance, e.g., the paths that it planned at earlier timesteps, but not from one instance to the next. It is first run on 3 training instances
and rejected if it solves none of them while a parent solves at least one. It is also rejected if the host falls back
to the port on more than 20\% of its calls.

\paragraph{Generations.} A run lasts at least $g_{\min}=10$ generations. After that, it continues while the score of the
population's best program on 30 in-run held-out instances has risen within the last 3 generations, up to $g_{\max}=20$
generations.

\paragraph{Selection Within a Run.} The start program, the best program of every generation and the two best programs
by training score are run on $n_v=50$ validation instances on separately seeded maps, at 60\,s. The rule first finds a
program that solves the most instances. Among the programs not significantly below that program (McNemar
$p\ge0.05$), the rule takes the lowest geometric mean of the SoC ratio to that program on the instances both solve,
and then the lowest median runtime.

\paragraph{Pick Among Runs.} The selected programs of the $K=3$ runs are run on 50 common validation instances (45 in H) at
60\,s, and the run whose program solves the most is the output. Ties go to the lower mean SoC/LB on the instances all
tied programs solve, and then to the lower median runtime. This pick was added after the first tests of the single runs. It uses validation instances only, and we report the results of all runs.

\paragraph{Interfaces.} The geometry code gives, for a body and a pose $s=(x,y,h)$, the cells $R(s)$ that the body covers, the moves $A(s)$ with the pose that each leads to, and, for a turn $a$, the cells $R(s,a)$ whose interior the body meets while turning, which include the cells of both end poses. The code computes $R(s,a)$ by sampling the turn on $2^{15}$ rays, which can miss an overlap thinner than about $10^{-3}$ of a cell; its tests compare the result with brute-force sampling. A pose or a turn is legal on a map only if all its cells are free. Two agents collide in a step if their end cells overlap, if both move and each ends on cells where the other started (a swap), or if the cells of one agent's turn meet the start, end or turn cells of the other. The toolbox offers a reservation table with five calls. \texttt{add\_path(i, poses)} stores a path of agent $i$ from the table's timestep 0, after which the agent stays at the last pose. \texttt{hold(i, pose, k)} stores agent $i$ standing at a pose for $k$ timesteps. \texttt{step\_ok(i, a, b, t)} returns whether agent $i$ can go from pose $a$ to pose $b$ between timesteps $t$ and $t+1$ without colliding with a stored path. \texttt{occupant(t, x, y)} returns the agent stored on a cell at a timestep, if any. \texttt{path(i, start, cap)} runs the low-level planner (space-time A*) and returns a shortest sequence of poses from \texttt{start} at timestep 0 to agent $i$'s goal, where the agent can then stay for good, that collides with no stored path, or nothing if it finds none within \texttt{cap} expansions, its horizon or the time limit. The table does not check stored paths against one another, and \texttt{path} does not check its start pose at timestep 0, so the calling program must keep them compatible. The validator takes an instance and a plan, i.e., a pose per agent and timestep, and accepts the plan only if every path starts at the agent's start pose, ends with the pivot on its goal cell and consists of legal moves, and no two agents collide in any step.

\section{Benchmark and Baseline Details}
\label{app:details}

\paragraph{Hardware of the Decomposition Sample.} The LA-MAPF decomposition sample ran on a laptop with an Intel Core
i7-1165G7 (4 cores) and 31\,GB of memory under Linux Mint 20.3, three processes at a time, with a 3\,GB cap on resident
rather than virtual memory, since the LA-MAPF driver reserves far more address space than it uses. The servers' compilers
are g++ 13.3 and 9.4.

\paragraph{Code Versions and the Time Limit.} The published methods run their authors' code, namely MD-PIBT at commit 650da4d, LayeredMAPF at 76983c7 and, for the LA-MAPF solvers, at a2b22fc. The time limit applies to the planner's search, after the instance's pose graphs and distance tables are built.

\paragraph{Benchmark.} We used nine map types, namely four warehouse layouts, blocks, empty, maze, rooms and
scatter. Tasks come in four structures, namely random, flow (goals across the map), swap (agents trade regions) and
stations (goals concentrated at stations). Starts and goals are drawn so that no agent is trapped by its own body.
Training, validation and test use separately seeded maps and tasks. For three map types (empty and two warehouse
types), the generator yields few distinct layouts, so their validation and test maps repeat layouts seen in training,
with new tasks. Densities and the task structures' strength were set with the simple baselines of
Section~\ref{sec:setup} only, for held-out types too, and \tool{} played no part in setting them. Two map types are
held out of training in each setting (warehouse-tight and scatter in S1 and R, rooms and scatter in S2, S3 and H), and
the stations structure is never used in training. A map type is left out of a setting's test when no density qualifies
or the fleet cannot be placed. Thus S2 and S3 have no warehouse-tight test instances, and H has no maze, warehouse-deep
or warehouse-tight ones.

\paragraph{The LNS2 Port.} Our port starts from soft prioritized planning, in which colliding paths are allowed and
counted, chooses neighborhoods adaptively among target-based, collision-based and random rules, and accepts a new plan
when the number of colliding pairs does not grow. It runs over a soft version of our reservation table, with the same
body, sweep and following rules. Its space-time A* has no limit on path length and a tuned cap on expansions (0.3M or
2M). Its collision count (the agents met at each step, plus those met while parked) also differs in detail from that of
SIPPS. We tuned it per setting like \texttt{pp\_pibt}, with 12 configurations and the defaults on 20 instances per
setting, and then the best three or four on 33--36 validation instances. The selected values are as follows. For \texttt{pp\_pibt}: at most 5 orders per replan, 5\% of the time limit for the first plan and a retry interval of 10 timesteps in S1 and H; 10 orders, 20\% and 5 timesteps in S2 and R; and its defaults in S3 (5 orders, 50\% and 10 timesteps); a search in a replan has a cap of 20{,}000 expansions. For the LNS2 port: neighborhoods of 8 agents (4 in R) and a cap of 2M expansions (0.3M in S2), which are its defaults except in S2 and R. Throughout, ``by hand'' means outside \tool's loop: like the hosts, the LNS2 port and \texttt{pp\_pibt} were designed by us and implemented with an LLM coding assistant under our direction.

\section{Further Checks of the Baselines and Map Size}
\label{app:checks}

These checks make no LLM calls. They use the programs and the tuned parameters of the main study unchanged, with
120\,s and 3\,GB per run.

\paragraph{MD-PIBT Tuned.} We tuned MD-PIBT in R as we tuned \texttt{pp\_pibt} and the LNS2 port: 12 configurations
(a window of 2, 3 or 4 steps, EPIBT or PIBT paths, and a step limit of 10 or 30 times the longest distance) and the
defaults on 20 instances, and then the best three on 36 validation instances. The defaults solve 1 of the 20, and no
configuration solves more; on validation, none of the three solves any instance. The defaults are thus also the tuned
parameters, and the MD-PIBT results stand. About half of its unsolved test runs at the target density use the full
120\,s, and the rest stop earlier at the step limit or in a stall.

\paragraph{LA-MAPF with Turns.} In S1, LA-CBS, LA-CBSH2-RTC and LA-LaCAM solve no test instance. We also ran them in
S2, S3 and H on one test instance per map type, task structure and density (96, 96 and 72 instances).
Table~\ref{tab:lamapfturns} gives the instances solved. The CBS variants mostly reach the time limit and LA-LaCAM the
memory cap, as in S1. In H, LA-MAPF's precomputation rejects 6 of the 72 instances, because with H's rear pivot some
start or goal poses are unusable in its model.

\begin{table*}[tp]
\centering
\small
\setlength{\tabcolsep}{3pt}
\begin{tabular}{llrrrrrrr}
\toprule
 & & & & Tuned & LNS2 & \multicolumn{3}{c}{\tool's outputs} \\
\cmidrule(lr){7-9}
 & density & inst. & LA-MAPF & \texttt{pp\_pibt} & port & PIBT & LaCAM & \texttt{pp\_pibt} \\
\midrule
S2 & low & 32 & 2 & 21 & 23 & 23 & 18 & 21 \\
 & target & 32 & 1 & 12 & 16 & 19 & 13 & 12 \\
 & high & 32 & 0 & 10 & 11 & 16 & 5 & 10 \\
\midrule
S3 & low & 32 & 0 & 21 & 25 & 25 & 24 & 20 \\
 & target & 32 & 1 & 12 & 16 & 13 & 12 & 10 \\
 & high & 32 & 1 & 9 & 13 & 10 & 9 & 10 \\
\midrule
H & low & 24 & 0 & 10 & 16 & 15 & 15 & 10 \\
 & target & 24 & 0 & 7 & 14 & 13 & 16 & 8 \\
 & high & 24 & 0 & 3 & 12 & 8 & 15 & 3 \\
\bottomrule
\end{tabular}
\caption{LA-MAPF in the settings with turns: instances solved within 120\,s and 3\,GB on a sample of the test
instances, by LA-MAPF (any of its three solvers), tuned \texttt{pp\_pibt}, the LNS2 port and \tool's output for each
algorithm (from the main tests, on the same instances).}
\label{tab:lamapfturns}
\bigskip
\setlength{\tabcolsep}{3.5pt}
\begin{tabular}{llrrrrrr}
\toprule
 & & \multicolumn{3}{c}{\tool's outputs} & & Tuned & LNS2 \\
\cmidrule(lr){3-5}
 & density & PIBT & LaCAM & \texttt{pp\_pibt} & PP & \texttt{pp\_pibt} & port \\
\midrule
S1 & 0.5 & 68 & 43 & 56 & \textbf{72} & 56 & 54 \\
 & 0.625 & \textbf{71} & 24 & 7 & 47$^*$ & 6$^*$ & 6$^*$ \\
\midrule
S2 & 0.5 & 32 & 24 & 19 & 19 & 22 & \textbf{39} \\
 & 0.625 & 11 & 1 & 4 & 7 & 4 & \textbf{24}$^*$ \\
\midrule
S3 & 0.25 & 76 & 65 & 69 & 64$^*$ & 67$^*$ & \textbf{78} \\
 & 0.375 & 61 & 44 & 58 & 49$^*$ & 56 & \textbf{67} \\
\midrule
R & 0.5 & \textbf{69} & -- & -- & \textbf{69} & 58 & 36$^*$ \\
 & 0.625 & 40 & -- & -- & \textbf{46} & 24$^*$ & 7$^*$ \\
\midrule
H & 0.5 & \textbf{65} & 55 & 47 & 33$^*$ & 33$^*$ & 63 \\
 & 0.625 & \textbf{47} & 27 & 13 & 12$^*$ & 13$^*$ & 38 \\
\bottomrule
\end{tabular}
\caption{Maps of 64$\times$64 cells: success rate (\%) over all instances (72 per row, 60 in H), with the density as a
fraction of the 32$\times$32 target density. The best value per row is in bold. $^*$Significantly different from the
PIBT output (exact McNemar test on the same instances, $p<0.05$, not corrected for multiple comparisons).}
\label{tab:size64}
\end{table*}

\paragraph{The LNS2 Port with Five Times the Time.} We re-ran the LNS2 port with 600\,s instead of 120\,s, with the same
tuned parameters, on a random sample of its 120\,s timeouts on target-density instances that some planner solves (at
most 80 per setting). From the share solved in the sample, we estimate its success rate at 600\,s over the
known-solvable instances as 15\% in S1 (11\% at 120\,s), 69\% in S2 (58\%), 98\% in S3 (96\%), 26\% in R (24\%) and
84\% in H (77\%). Against
\tool's best output at 120\,s (76, 80, 88, 75 and 84\%), only the comparison in H changes, to a tie. Its cap on
expansions binds in S2 only, in 15\% of its unsolved runs there.

\paragraph{Maps of 64$\times$64 Cells.} All other results are on 32$\times$32 maps. We generated the nine map types at
64$\times$64 cells, with the same room, shelf, corridor and block sizes, and ran \tool's 13 outputs unchanged, with PP,
tuned \texttt{pp\_pibt} and the LNS2 port, on one instance per map type, task structure and test seed (two seeds; 72
instances, 60 in H). A density is a fraction of each map type's 32$\times$32 target density, taken as the share of free
cells that the bodies cover. A pilot with PP and tuned \texttt{pp\_pibt} at 0.25, 0.5, 0.75 and 1 chose the first level
by the rule of Section~\ref{sec:setup} (per setting, with 120\,s): 0.5 (0.25 in S3), about twice the 32$\times$32 fleets
on four times the area. After reading its results, we added a second level halfway to the pilot's next step: 0.625
(0.375 in S3). In S2 and H it is denser than the rule allows, since PP and tuned \texttt{pp\_pibt} solve at most 13\%
there.
Table~\ref{tab:size64} gives the results. The PIBT output is the best output in all ten cases. It solves more instances
than tuned \texttt{pp\_pibt} in all ten, by 5--65 points, significantly in five. Against the strongest reference planner in
each case (PP or the LNS2 port), it does not differ significantly in eight of the ten cases (above in two, equal in one and below in five), leads in S1 at the
higher density, and trails the LNS2 port in S2 at the higher density. The outputs thus stay close to the
strongest reference planners on maps four times larger than those they were evolved on, although their wide margins over
PP and the LNS2 port at 32$\times$32 in S1, S2 and R do not recur here.

\section{The Closest Works}
\label{app:closest}

Table~\ref{tab:closest} compares how the two closest works \citep{tang2026lateautumn,eder2026policysearch} and ours are
run and evaluated, as reported in each paper.

\begin{table*}[tp]
\centering
\small
\setlength{\tabcolsep}{3pt}
\begin{tabular}{>{\bfseries\raggedright\arraybackslash}p{2.4cm}*{2}{>{\raggedright\arraybackslash}p{4.4cm}}>{\columncolor{thiswork}\raggedright\arraybackslash}p{4.4cm}}
\toprule
 & \textbf{Late Autumn} & \textbf{Policy Search} & \textbf{This work} \\
\midrule
Goal & specialize a lifelong planner to one site & improve or build a lifelong planner per case & adapt existing algorithms to new agent models \\
Agents & point agents & point agents, and shaped agents (CGAR) & multi-cell rectangles, five agent models \\
Edit surface & whole repository & whole planner & one function of a fixed planner \\
Driven by & autonomous LLM agents & LLM agents steered by people & a fixed loop \\
Held-out tests & fresh seeds and 7 one-factor changes, one of them another layout & new random maps and one held-out warehouse & map types, a task structure and an agent model (with its own training) \\
Repeats & six campaigns (LLMs, knowledge settings) & one search per case & three runs per setting--algorithm pair, each reported \\
Cost & 7--34 active hours per campaign & \$700 and \$4,800 per search & \$13--42 and 3--30 wall-clock hours for three runs \\
\bottomrule
\end{tabular}
\caption{The two closest works and ours, as reported in each paper.}
\label{tab:closest}
\end{table*}

\paragraph{\texttt{pp\_pibt} and Local Guidance.}
We wrote \texttt{pp\_pibt} by hand, as a clean version of the best program of an evolution run of the PIBT step made
before v1. An ablation of that program traced its results to a few ideas, namely prioritized planning of whole trips with
restarts of the order, redone during the run from the current configuration, with an exact model of turn sweeps, and
PIBT's step as the fallback. \texttt{pp\_pibt} implements these ideas directly with the host's reservation table and
space-time A*, to separate what the LLM found from how it implemented it. At each timestep, it replans when needed (at
the start, when a planned agent is off its plan, and periodically while some agents have no plan). Agents that cannot
be planned move to the front and planning restarts, within a limit on attempts or time, and the order that plans the
most agents is kept. Agents left without a plan keep their current cells reserved for a few steps, so that agents planned
afterwards route around them. Its default order plans large bodies first, then longer trips.

Local guidance \citep{arita2026localguidance} and its lifelong version \citep{arita2026lifelong} share the core idea
with \texttt{pp\_pibt} and with many evolved programs (Section~\ref{sec:insights}). Space-time paths planned one agent at a time steer PIBT's choice of moves, as the first preference of each agent. They differ in five respects. (i)
Local guidance plans windows of 5 to 20 steps, whereas \texttt{pp\_pibt} plans whole trips. (ii) Local guidance
penalizes collisions between guidance paths softly, whereas \texttt{pp\_pibt} reserves the planned paths, and an agent
that cannot be planned is left unplanned. (iii) Local guidance rebuilds the guidance at every configuration that LaCAM
generates (at every timestep in the lifelong version), whereas \texttt{pp\_pibt} replans when a plan breaks or
periodically. (iv) Local guidance orders the agents by their number of collisions and refines the guidance a few
times, whereas \texttt{pp\_pibt} restarts with new orders. (v) Local guidance runs inside LaCAM's search and is
designed for point agents, whereas \texttt{pp\_pibt} takes one PIBT step per timestep for agents with bodies and
sweeps. \texttt{pp\_pibt} is thus close to the hard-constraint, whole-trip case of guidance, which
\citet{arita2026localguidance} identify with prioritized planning.

\onecolumn
\section{Prompts}
\label{app:prompts}

Each request consists of a system prompt and a user prompt, and the LLM receives no other text. The code builds both
from fixed templates. We reproduce them verbatim below, and the repository has the system prompt of every run and the
user prompt and the response of every request. The prompts use the working terms of our code: a host planner is a
host, the baseline is the port's program, the fitness is the score (shown a second time as the mean quality), and the
slot errors are the calls on which the host used the port's program instead.

\paragraph{System Prompt.}
The system prompt is the same in every request of a run and in every run of an algorithm in a setting, with either
LLM. It states the problem, the host and what it guarantees, the slot's signature and contract, the interface that the
slot code may call (a read-only view of the instance, the step interface of PIBT and LaCAM, and the toolbox), the
rules that the static check enforces, and the format of the answer. The first listing is the system prompt of PIBT in
S2. It changes with the setting and the algorithm in three places. (i) The lines on motion and bodies in the problem
section are generated from the setting's definition. For example, in S1 they read ``Motion (translate4): each step an
agent waits or does one of: move one cell along +x, +y, -x or -y. The heading never changes, so a body keeps its
orientation all run. Bodies (length x width cells, length along the heading): 2x2, 3x2, 1x1.'' (ii) The host section
and the contract are the algorithm's, and the second listing gives them for LaCAM and \texttt{pp\_pibt}. LaCAM's
prompt is otherwise that of PIBT, with one sentence added to the rule on state (``In LaCAM the calls follow the search,
which backtracks between configurations, not time order.''). The prompt of \texttt{pp\_pibt} has no step interface,
since its slot does not move the agents. (iii) In the ablation without the toolbox, the toolbox section is absent.

\paragraph{User Prompt.}
The user prompt shows the parents, each with its score, the number of training instances that it solves, its code and
the idea that its author stated, i.e., the first 600 characters of the text before the code in the response that wrote
it. For improve and simplify, it then shows the two training instances on which the first parent scores lowest, each
with the outcome of the planner, a drawing of the map and the list of the agents. It ends with the reasons for the
last three rejections, if any, and the operator's instruction, which is one of the following.
\begin{itemize}
\item Improve: ``Write an improved version of Parent 1 that fixes the failures shown, keeping what works.''
\item Combine: ``Write a new version that combines the strongest ideas of the parents into one rule.''
\item Explore: ``Write a version based on a substantially different idea from all parents shown.''
\item Simplify: ``Write a shorter, clearer version of Parent 1 that keeps its behaviour on the cases shown.''
\end{itemize}
In the independent-sampling baseline, the user prompt holds only the start program and the instruction ``Write an
improved version of this program for the problem above, so that it solves as many instances as possible.'' The third
listing is an improve request from the second generation of the S2 PIBT run whose program the pick among runs
selected. Two parts are left out, as marked in square brackets.

\lstdefinestyle{prompt}{basicstyle={\fontsize{6.6pt}{7.7pt}\selectfont\ttfamily},breaklines=true,breakindent=0pt,columns=fixed,
	keepspaces=true,upquote=true,frame=single,framesep=3pt,xleftmargin=4pt,xrightmargin=4pt,aboveskip=4pt,belowskip=8pt}

\medskip\noindent\textbf{The system prompt of PIBT in S2.}
\begin{lstlisting}[style=prompt]
You design components of multi-agent path finding planners. You write one Python function at a time.

## Problem
Multi-agent path finding with LARGE agents: rectangles of different sizes on a 4-connected grid with obstacles.
Motion (forward_backward_rotate): each step an agent waits or does one of: move one cell forward along its heading; move one cell backward; turn 90 degrees left or right about its pivot.
A turn occupies every cell the body sweeps while turning; next to walls a body may have no room to turn.
Bodies (length x width cells, length along the heading): 2x2 (pivot at its centre), 3x2 (pivot at (1.5, 0.5)), 1x1 (pivot at its centre). Pivots are in body coordinates at heading 0, from the rear-right corner.
An agent may enter a cell another agent leaves in the same step.
Two agents may never overlap or swap through each other, and a turning agent's sweep may not touch cells another agent occupies during that step. Goal: every agent at its goal, minimising the sum of the times at which agents reach their goals for good. Failures are timeouts or deadlocks.

## Host planner (pibt)
PIBT for large agents: every timestep, agents choose their next pose in priority order and may push lower-priority agents out of the way (recursively, for every agent in the way).
Guarantee the host keeps for ANY code you write: None for large agents (standalone PIBT is incomplete); the host validates every step, so plans are always valid.

## The function you write: `generate`
Signature: `def generate(order, step, view) -> None`
Contract: Assign a next pose to agents for one timestep of PIBT, using the `step` API below. `order` lists the agents, highest priority first. Use step.check before step.assign, and push blockers recursively; roll back failed branches with step.mark/step.undo. Agents left unassigned wait if that is legal. Return nothing. There is no search around this step: a step that leaves agents stuck repeats, so avoiding deadlocks and livelocks across timesteps is up to this function.
If the function raises or breaks the contract, the host silently uses the baseline instead (so errors only cost
performance). It is called many times per run, so keep it fast (no expensive loops over the whole map per call).

`view` (read-only, same for the whole run):
  view.n_agents, view.width, view.height        ints
  view.agents[i]   dict: id, length, width, area (cells), pivot (x, y) in body coordinates at heading 0,
                         motion ("translate4" | "forward_rotate" | ...), start (x, y, h),
                         goal (x, y, h or None), start_dist (steps from start to goal alone)
  view.free(x, y)            -> bool   cell is inside the map and not an obstacle
  view.dist(i, pose)         -> int    steps for agent i from pose (x, y, h) to its goal,
                                       ignoring other agents (>= view.INF if unreachable)
  view.fits(i, pose)         -> bool   agent i's body fits on free cells at pose
  view.cells(i, pose)        -> list of (x, y) cells covered by agent i's body at pose
  view.neighbours(i, pose)   -> list of poses reachable in one step on the empty map (incl. waiting)
  view.INF                   unreachable-distance threshold
Headings h: 0 = +x, 1 = +y, 2 = -x, 3 = -y. Poses are (x, y, h) tuples.

`step` (one joint step from the current configuration; poses are (x, y, h)):
  step.n_agents
  step.pose(i)            current pose of agent i
  step.assigned(i)        next pose already chosen for agent i, or None
  step.constrained()      agents whose next pose LaCAM fixed before your code runs
  step.options(i)         list of dicts, one per legal next pose on the static map:
                          pose, dist (steps to goal), wait (bool), turn (bool),
                          blockers (count), blocker_ids (agents now covering cells it would enter)
  step.rank(i, options)   indices of options in the baseline preference order
  step.check(i, pose)     -> (ok, blockers): ok if compatible with everything assigned so far;
                          blockers = unassigned agents that must move away (push them)
  step.sweepers(i, pose)  for a turn blocked only by unassigned agents standing in its sweep:
                          their ids; otherwise None
  step.assign(i, pose)    commit agent i's next pose (only after check(i, pose) was ok)
  step.clear(i, pose)     agent i waits this step and reserves the sweep of the turn to `pose`
                          (only if sweepers(i, pose) is not None); returns the agents to push out
  step.blockers_of(i)     unassigned agents covering cells that assigned agent i will enter
  step.mark() -> m        and step.undo(m): roll back every assignment made after mark()
  step.exhausted()        True once the per-step work budget is used up (stop pushing)
  step.time               the current timestep: steps since the start in PIBT; in LaCAM the depth of the
                          configuration being expanded (the search backtracks, so it can go down as well as up)
  step.state(i)           dict: pose, dist, at_goal, elapsed (steps since last at goal), time
Agents left unassigned when your function returns wait, if that is legal; otherwise the
step fails and LaCAM tries another successor.

`view.toolbox` (fast planning primitives of the host, C++; use them instead of writing your own reservation table or
space-time search):
  tb = view.toolbox
  table = tb.new_table()        an empty space-time reservation table; keep it in module state if you reuse it.
                                Time t counts steps from when YOU decide (e.g. table built at timestep step.time = T:
                                its t = 0 is timestep T); bodies, turn sweeps and following are modelled exactly.
  table.add_path(i, poses)      reserve agent i's poses [p0, p1, ...] at t = 0, 1, ...; consecutive poses must be equal
                                (wait) or one legal move apart; the agent stays at the last pose for good (parked)
  table.hold(i, pose, k)        reserve agent i standing at `pose` for t = 0 .. k-1
  table.path(i, start, cap=20000)  shortest space-time path (list of poses from `start` at t = 0 to agent i's goal, where
                                it can then stay for good) avoiding everything reserved, or None (no path within the
                                horizon, the expansion cap, or the run's time budget). Cost grows with the cap.
  table.step_ok(i, a, b, t)     can agent i move from pose a to pose b between t and t + 1 without conflicts?
  table.occupant(t, x, y)       agent reserved on cell (x, y) at time t, or None
Invalid arguments raise ValueError (the host then uses the baseline for that call).

## Rules for the code
- Define exactly one top-level function named `generate` (helpers may be nested inside it or defined above it).
- Allowed imports: math, random, heapq, itertools, functools, collections, bisect, statistics, operator, numpy.
- For randomness create `rng = random.Random(<seed derived from the inputs>)`; the global `random.*` functions
  and numpy's global RNG are not allowed (results must be reproducible).
- No file, network or OS access, no print, no `global` statements (nested helpers may use `nonlocal`),
  no assigning to attributes of any object,
  no attributes starting with an underscore, no str.format (use f-strings).
- The documented attributes and keys always exist; there is no need for getattr/hasattr or try/except around them.
- You may keep state between calls in module-level containers (e.g. a dict of visit counts or cached tables), mutated in place
  (rebinding them would need `global`, which is not allowed). The program is loaded afresh for every planner run (one task set), so such state lasts for that run only.
  Apart from such state, be deterministic given the inputs.

## Answer format
First, at most five sentences on the idea and why it should help on the failures shown. Then exactly one
```python code block with the complete program.
\end{lstlisting}

\noindent\textbf{The host section and the contract of LaCAM and of \texttt{pp\_pibt}.}
\begin{lstlisting}[style=prompt]
## Host planner (lacam)
LaCAM for large agents: a complete search over joint configurations whose successor generator is the large-agent PIBT step. Better generator rules mean fewer search nodes and better solutions; completeness holds whatever the rules do.
Guarantee the host keeps for ANY code you write: LaCAM stays complete for any code in this slot (the host validates every step).

## The function you write: `generate`
Signature: `def generate(order, step, view) -> None`
Contract: Assign a next pose to agents for one joint step of LaCAM, using the `step` API below. `order` lists the agents not yet assigned, highest priority first. Use step.check before step.assign, and push blockers recursively; roll back failed branches with step.mark/step.undo. Return nothing.


## Host planner (pp_pibt)
Online prioritized planning executed by PIBT pushing: agents are planned one by one with space-time A* against the plans of earlier agents (with order restarts), and every timestep PIBT moves them, planned agents first, each preferring its planned next pose and pushing agents in its way. Your function decides when to replan, which agents, and in what order; replanning everyone is slow at high density.
Guarantee the host keeps for ANY code you write: None to lose (pp_pibt is incomplete); every step is checked by the host, so plans are always valid.

## The function you write: `replan`
Signature: `def replan(view, state) -> dict | None`
Contract: Called once per timestep, before the agents move. Decide whether to (re)plan now, which agents, and in what priority order. `state` is a dict: time (the timestep), poses (list of (x, y, h) per agent), at_goal (list of bool), planned (dict agent -> steps left on its plan), off_plan (planned agents not where their plan says), unplanned (agents without a plan), order (the current priority order: all agent ids, planned ones first), last_plan (timestep of the last replan), replans (how many so far), retry (the host's retry interval), time_used (share of the time limit used). Return None to keep the current plans this step, or a dict {"order": [agent ids], "keep": bool}. The listed agents are planned now, in that order (prioritized planning with restarts against everything reserved). keep=False: every agent is planned, the unlisted ones after the listed, in their current order. keep=True: every unlisted agent that is on its plan keeps it and is reserved first; unlisted agents without a plan stay unplanned. A planned agent that is off its plan cannot keep it: if you leave it out, the host appends it to the list. Agent ids must be distinct and in range.
\end{lstlisting}

\noindent\textbf{A user prompt (improve; PIBT in S2, second generation).}
\begin{lstlisting}[style=prompt]
## Parent 1 (fitness 0.017; solved 3/60 instances; mean quality 0.017; slot errors 0)
```python
[... the parent's program, 194 lines, left out here ...]
```

Idea stated by its author: Instead of reacting one step at a time, each agent follows a space-time path planned with the toolbox, and PIBT pushing is kept only to repair conflicts. Paths are planned once at the start, longest trips first. After that, only agents that drift off their path are replanned, around the paths the others are still following. Planned agents move first, so a consistent plan runs without the deadlocks and endless shuffling of plain large-agent PIBT. An agent that stays without a path for too long (for example, its route crosses an agent parked at its goal) triggers a full replan with it at top pri

## Instances where Parent 1 does worst
### Instance e2944c389b16b0d2 (32x32, 8 agents): status=failed, quality=0.00, runtime=0.9922, stats={"steps": 544, "reason": "step limit", "at_goal": 0}
Upper case = start, lower case = goal, '@' = obstacle, '+' = goal overlapping something.
```
@@@@@@@@@@@@@@@@@@@@@@@@@@@@@@@@
@...@...........h...@....f..@@@@
@...@...............@.......@@@@
@...@..E............@.......@@@@
@...@@@@@...@@@@@...@...@@@@@@@@
@...@.......@...@...@.......@@@@
@...@.......@...@...@.......@@@@
@...@.......@...@...@.......@@@@
@...@...@@@@@...@...@@@@@..d@@@@
@.......@.......@...........@@@@
@.......@.......@...........@@@@
@.......@.......@g..........@@@@
@@@@@@@@@...@...@@@@@@@@@...@@@@
@F..........@...........@...@@@@
@....BB..cc.@...........@...@@@@
@....BB..cc.@...........@...@@@@
@G..@...@++@@@@@@...@@@@@...@@@@
@H..@...@bb.....@...@.......@@@@
@...@...@bb.....@...@.......@@@@
@...@...@.......@...@.......@@@@
@...@..D@...@...@...@...@@@@@@@@
@...@...@...@...@...@...@...@@@@
@...@AA.@...@...@...@...@...@@@@
@.CC@AA.@...@...@..e@...@...@@@@
@.CC@@@@@...@...@@@@@...@...@@@@
@.CC......aa@...............@@@@
@.........aa@...............@@@@
@...........@...............@@@@
@@@@@@@@@@@@@@@@@@@@@@@@@@@@@@@@
@@@@@@@@@@@@@@@@@@@@@@@@@@@@@@@@
@@@@@@@@@@@@@@@@@@@@@@@@@@@@@@@@
@@@@@@@@@@@@@@@@@@@@@@@@@@@@@@@@
```
A: 2x2 forward_backward_rotate start=(6, 23, 1) goal=(11, 26, None)
B: 2x2 forward_backward_rotate start=(6, 15, 0) goal=(10, 18, None)
C: 3x2 forward_backward_rotate start=(3, 24, 1) goal=(10, 15, None)
D: 1x1 forward_backward_rotate start=(7, 20, 0) goal=(27, 8, None)
E: 1x1 forward_backward_rotate start=(7, 3, 0) goal=(19, 23, None)
F: 1x1 forward_backward_rotate start=(1, 13, 0) goal=(25, 1, None)
G: 1x1 forward_backward_rotate start=(1, 16, 0) goal=(17, 11, None)
H: 1x1 forward_backward_rotate start=(1, 17, 0) goal=(16, 1, None)

[... the second instance (55 agents), in the same format, left out here ...]

## Recently rejected programs (avoid these mistakes)
- rejected: host fell back to the baseline on 1859/2088 calls (exceptions or contract violations)

## Task
Write an improved version of Parent 1 that fixes the failures shown, keeping what works.
\end{lstlisting}

\end{document}